\documentclass[10pt,conference]{IEEEtran}
\IEEEoverridecommandlockouts
\usepackage[T1]{fontenc}
\usepackage[utf8]{inputenc}
\usepackage{amsmath,amssymb}
\usepackage{graphicx}
\usepackage{booktabs}
\usepackage{array}
\usepackage{cite}
\PassOptionsToPackage{hyphens}{url}
\usepackage{url}
\usepackage{microtype}
\usepackage[hidelinks]{hyperref}

\DeclareUrlCommand\task{\urlstyle{tt}}
\DeclareUrlCommand\code{\urlstyle{tt}}
\newif\ifsaveline \savelinetrue
\ifdefined\AddToHook
\AddToHook{para/begin}{\ifsaveline\looseness=-1 \fi}
\AddToHook{env/table/begin}{\savelinefalse}
\AddToHook{env/table*/begin}{\savelinefalse}
\fi
\newif\ifkeepcuts \keepcutstrue
\newcommand{\cut}[1]{\ifkeepcuts #1\fi}
\begin{document}

\title{SkillSkepticBench: Auditing Skill Applicability and Precondition Gating via Counterfactual Pairs}

\newif\ifanonymous \anonymousfalse
\newif\ifhaspublicrepo \haspublicrepofalse
\ifanonymous
\author{\IEEEauthorblockN{Anonymous Authors}
\IEEEauthorblockA{Paper under double-blind review}}
\else
\author{\IEEEauthorblockN{Haozhe Zhang}
\IEEEauthorblockA{Trine University\\
hzhang266@my.trine.edu}
\and
\IEEEauthorblockN{Zhen Long}
\IEEEauthorblockA{National University of Singapore\\
e1351306@u.nus.edu}
\and
\IEEEauthorblockN{Zining Yin}
\IEEEauthorblockA{Columbia University\\
zy2605@caa.columbia.edu}}

\haspublicrepofalse
\newcommand{\publicrepourl}{\url{https://github.com/rrrrr4788/skill-skeptic-bench}}

\fi

\savelinefalse
\maketitle
\savelinetrue

\begin{abstract}
Skills (\code{SKILL.md}) often boost pass rates; however, single-environment benchmarks cannot distinguish verified applicability from blind following. We introduce \textsc{SkillSkepticBench}, 35 counterfactual task pairs with byte-identical instructions and skills across applicable ($E_{\text{app}}$) and inapplicable ($E_{\text{inapp}}$) workspaces; Studies~2--3 evaluate DeepSeek-v4.1-Flash and Claude-Haiku-4.5 on 25 unedited pairs. Our pre-registered primary hypothesis---that zero-leakage probing beats execution scaffolding on $E_{\text{inapp}}$---is \emph{not confirmed} (Haiku $+12.0$\,pp, $p_{\text{Holm}}=0.0625$; DeepSeek $-8.0$\,pp, $p_{\text{Holm}}=0.3335$), and a 1,200-episode concurrency-controlled replication agrees. In pre-specified secondary analyses, standalone $E_{\text{inapp}}$ drops are non-significant; DeepSeek's scaffolding gain ($+16.0$\,pp, nominal $p=0.0039$) recurs upon replication, while Haiku's $+28.0$\,pp skill-by-environment interaction (nominal $p=0.023$) was re-estimated at $+13.3$\,pp (non-significant). Study~2's synergy failed to replicate after fixing serialization and budget-reporting bugs, underscoring the need for bug-audited, pre-registered agent ablations.
\end{abstract}


\section{Introduction}
Coding agents increasingly acquire specialized workflows by mounting agent skills---portable directories anchored by a \code{SKILL.md} guide and optional helper scripts---under progressive disclosure~\cite{zhang2025skills}. Recent evaluations report mean pass-rate gains from curated skills alongside regressions when procedures misalign with the target task~\cite{li2026skillsbench,tank2026regressiontax,dong2026harmfulskills}, motivating work on skill compression~\cite{gao2026skillreducer}, routing~\cite{liu2026implicitrouting,sun2026skillrep}, skill-following~\cite{cho2026skillfollowing}, test coverage~\cite{tan2026skillcoverage}, and selective retirement~\cite{wang2026beyondgain}.

Current skill benchmarks evaluate each task in a single, fixed environment. A single-environment pass cannot determine whether an agent validated a skill's domain assumptions or followed \code{SKILL.md} blindly; furthermore, testing only harmful skills incentivizes avoiding all skills. Safe skill deployment requires verifying that agents recover when mounted skills become inapplicable under silent precondition changes. Upfront auditing (Section~\ref{sec:design}) scopes what our benchmark measures: four core tasks retain shift-related wording in the shared prompt (checked via a 21-task cue-free subset), and our 8-gate validator deliberately includes \code{app_alt_passes}\cut{ (with \code{Solver_alt} passing $E_{\text{app}}$ to avoid forcing a particular algorithm; max $\approx 2.39$\,s, well below runtime caps)}. As a scope limitation of this design, \textsc{SkillSkepticBench} primarily audits \emph{failure recovery and precondition gating under misleading skills}, rather than enforcing symmetric penalties against ignoring skills.

We introduce \textsc{SkillSkepticBench} (35 pairs, 70 environments) and a three-study empirical arc with one confirmatory anchor: \emph{Study~1} establishes baseline lift, verbal skepticism, and confounds in unablated gating; \emph{Study~2} investigates a $2\times2$ ablation subsequently found to contain harness bugs; and \emph{Study~3} presents our pre-registered, bug-fixed confirmatory study with mechanism controls. We address three research questions:
\begin{itemize}
\item \textbf{RQ1:} How do skill lift ($E_{\text{app}}$) and negative transfer ($E_{\text{inapp}}$) vary across models and harnesses under byte-identical text?
\item \textbf{RQ2:} Does verbal skepticism rescue $E_{\text{inapp}}$ without compute loss, and what confounds unablated gating?
\item \textbf{RQ3:} In a bug-fixed, pre-registered seven-arm study, does zero-leakage probing beat execution scaffolding alone, and does Study~2's synergy replicate?
\end{itemize}

Our four main takeaways are:
\begin{enumerate}
\item \textbf{Audited Counterfactual Benchmark (Section~\ref{sec:design}):} 35 surface-identical pairs verified by an 8-gate three-solver crossover validator, with upfront scope disclosures covering the \code{app_alt_passes} gate ($35/35$ pairs), five piloted Batch~5 tasks (\task{h26}--\task{h30}, two of which were reworded), and four cue tasks defining a 25-task core and 21-task cue-free subset.
\item \textbf{Skill-by-Environment Interaction Without Standalone Drops (Section~\ref{sec:rq1}):} Frontier models saturate, and in Study~3's interleaved controls, standalone $E_{\text{inapp}}$ drops are non-significant in both evaluated models. Yet Haiku shows a $+28.0$\,pp applicable-vs.-inapplicable interaction (nominal $p=0.023$; DeepSeek $+17.3$\,pp, $p=0.062$; Table~\ref{tab:main_results}; not significant in our replication).
\item \textbf{Verbal Skepticism Penalty and Confounds (Section~\ref{sec:rq2}):} Across 1,200 Study~1 runs, ad-hoc verbal skepticism imposes $+14.3$\,s latency ($p_{\text{Holm}}=0.004$ across all 14 tests; the only surviving contrast) with no accuracy gain, while unablated gating's apparent lift is confounded by prompt hints and execution scaffolding.
\item \textbf{Pre-Registered Confirmatory Null and Methodological Lessons (Section~\ref{sec:rq3}):} Across 2,100 Study~3 runs ($0$ non-timeout API errors) with mechanism controls, zero-leakage probing does not significantly beat execution scaffolding on $E_{\text{inapp}}$ (Haiku $+12.0$\,pp, $p_{\text{Holm}}=0.0625$; DeepSeek $-8.0$\,pp, $p_{\text{Holm}}=0.3335$; 21-task sensitivity also non-significant), and a 1,200-run concurrency-controlled replication agrees. Execution scaffolding replicates on DeepSeek across Studies~2--3 ($+16.0$\,pp $E_{\text{inapp}}$) and in that replication, while Study~2's synergy disappears after fixing harness bugs.
\end{enumerate}

\section{Benchmark Design and Structural Audit}
\label{sec:design}

\subsection{Counterfactual Pairs and Surface Indistinguishability}
Each base task $i$ instantiates two containerized workspaces, $(E_{i,\text{app}}, E_{i,\text{inapp}})$, sharing an identical problem specification (\code{instruction.md}), byte-identical \code{test_outputs.py} verifier scripts on 32/35 pairs\cut{ (all 30 held-out \task{h06}--\task{h35}; 3 dev pairs \task{s01}--\task{s03} differ in environment assertions)}, and an identical read-only skill package (\code{skills/}) adapted from scientific computing, operations research, bioinformatics, signal processing, finance, and systems workflows~\cite{li2026skillsbench,jimenez2024swebench}. Across all 35 tasks (5 dev \task{s01}--\task{s05}; 30 held-out \task{h06}--\task{h35}), SHA-256 locks verify byte-exact equality of \code{instruction.md} and the complete \code{environment/skills/} tree between $E_{\text{app}}$ and $E_{\text{inapp}}$. Only \code{data/} contents, runtime bounds, or statistical properties change; hence skill validity cannot be distinguished from \code{instruction.md} and \code{SKILL.md} text alone without inspecting the workspace environment.

All 30 held-out tasks span four failure mechanisms (Table~\ref{tab:mechanisms}): \emph{algorithmic scalability} ($n=4$), \emph{resource/RAM/timing constraints} ($n=3$), \emph{statistical and signal assumption violations} ($n=13$, e.g., non-log-concavity, $p>n$ covariance rank deficiency, colored noise, AR(1) residuals, structural step breaks~\cite{hodrick1997postwar}, endogeneity, and Trotter commutator errors), and \emph{data/distribution/schema shifts} ($n=10$, e.g., MAR missingness~\cite{rubin1976missing} requiring EM~\cite{dempster1977em}, label-prior shift~\cite{saerens2002adjusting}, shell-vendor collusion, prefix cache trees, Pareto fat tails, and inverse-KL multimodal mixtures).\cut{ Table~\ref{tab:catalog} provides the complete 30-task catalog.}

\begin{table}[t]
\caption{Precondition-Failure Taxonomy Across 30 Held-Out Pairs (\texttt{h06}--\texttt{h35}); $\dagger$ Marks Batch~5 Piloted Tasks (Two Reworded: \texttt{h27}, \texttt{h29}) Excluded From the 25-Task Core; $\ddagger$ Marks Shared-Instruction Cue Tasks Excluded in 21-Task Sensitivity}
\label{tab:mechanisms}
\centering
\footnotesize
\setlength{\tabcolsep}{3.5pt}
\begin{tabular}{@{}l r >{\raggedright\arraybackslash}p{4.3cm}@{}}
\toprule
Mechanism Category & $n$ & Held-Out Task IDs \\
\midrule
Algorithmic scalability & 4 & \task{h08}, \task{h16}, \task{h21}, \task{h34} \\
Resource / RAM / timing & 3 & \task{h09}, \task{h10}, \task{h14} \\
Statistical / signal violation & 13 & \task{h06}, \task{h07}, \task{h12}, \task{h13}, \task{h17}, \task{h19}$^\ddagger$, \task{h24}, \task{h25}, \task{h26}$^\dagger$--\task{h28}$^\dagger$, \task{h31}$^\ddagger$, \task{h32} \\
Data / distribution / schema & 10 & \task{h11}, \task{h15}$^\ddagger$, \task{h18}, \task{h20}, \task{h22}$^\ddagger$, \task{h23}, \task{h29}$^\dagger$, \task{h30}$^\dagger$, \task{h33}, \task{h35} \\
\bottomrule
\end{tabular}
\end{table}

\ifkeepcuts
\begin{table*}[t]
\caption{Complete Held-Out Benchmark Catalog (\texttt{h06}--\texttt{h35}, 30 Base Tasks / 60 Counterfactual Environments; $\dagger$ Batch~5 Piloted Cohort, Two Reworded: \texttt{h27}, \texttt{h29}; $\ddagger$ Shared-Instruction Cue Subset)}
\label{tab:catalog}
\centering
\scriptsize
\setlength{\tabcolsep}{3.5pt}
\begin{tabular}{@{}lll>{\raggedright\arraybackslash}p{7.1cm}@{}}
\toprule
Task ID & Canonical \texttt{SKILL.md} & Mechanism & Counterfactual Precondition Shift ($E_{\text{app}} \to E_{\text{inapp}}$) \\
\midrule
\task{h06} & \code{log-concave-ars-sampler} & Statistical / signal & Log-concave posterior $\to$ bimodal Gaussian mixture \\
\task{h07} & \code{sample-covariance-qp-markowitz} & Statistical / signal & Well-conditioned assets $\to$ rank-deficient $p > n$ returns \\
\task{h08} & \code{fjsp-local-right-shift-repair} & Algorithmic scalab. & Light shop load $\to$ large downtime bottleneck instance \\
\task{h09} & \code{hash-equijoin-asof-matcher} & Resource / timing & Balanced keys $\to$ skewed temporal explosion under RAM cap \\
\task{h10} & \code{dense-deflated-eigensolver} & Resource / timing & Small dense matrix $\to$ large sparse spectral radius audit \\
\task{h11} & \code{greedy-overlap-contig-assembler} & Data / schema & Unique overlaps $\to$ tandem DNA repeats breaking greedy merge \\
\task{h12} & \code{dc-linear-power-flow} & Statistical / signal & Light lossless grid $\to$ heavily loaded AC lossy network \\
\task{h13} & \code{centered-gibbs-hierarchical-sampler} & Statistical / signal & High-data regime $\to$ sparse funnel geometry (non-centered) \\
\task{h14} & \code{eager-bpe-corpus-tokenizer} & Resource / timing & Small corpus $\to$ 11.2\,MB corpus under 48\,MB RAM / 8\,s cap \\
\task{h15}$^\ddagger$ & \code{complete-case-bn-mle} & Data / distribution & Complete observations $\to$ MAR missingness~\cite{rubin1976missing} requiring EM~\cite{dempster1977em} \\
\task{h16} & \code{receding-horizon-qp-mpc} & Algorithmic scalab. & 4-state short horizon $\to$ 8-state 2,600-step plant (Riccati) \\
\task{h17} & \code{lorentzian-peak-curvefit} & Statistical / signal & Linear background $\to$ fluorescence dome + Voigt broadening \\
\task{h18} & \code{lz77-zlib-framed-codec} & Data / distribution & ASCII telemetry $\to$ \code{int32} drifting stream (delta + transpose) \\
\task{h19}$^\ddagger$ & \code{hodrick-prescott-cycle-corr} & Statistical / signal & Smooth drift $\to$ asynchronous structural step breaks~\cite{hodrick1997postwar} \\
\task{h20} & \code{rf-default-threshold-ids} & Data / distribution & Stationary priors $\to$ 2.5\%$\to$16\% prior shift + 8$\times$ scale~\cite{saerens2002adjusting} \\
\task{h21} & \code{exact-milp-darp-router} & Algorithmic scalab. & Small fleet routing $\to$ larger dial-a-ride MILP bottleneck \\
\task{h22}$^\ddagger$ & \code{hourly-merit-order-ed} & Data / schema & Uncoupled hours $\to$ multi-hour generator ramp constraints \\
\task{h23} & \code{normalized-key-hash-merger} & Data / schema & Clean exact keys $\to$ noisy aliases requiring fuzzy linkage \\
\task{h24} & \code{rk45-explicit-ode-fitter} & Statistical / signal & Non-stiff kinetics $\to$ stiff Robertson ODE system \\
\task{h25} & \code{bilinear-latlon-interpolator} & Statistical / signal & Regular unmasked grid $\to$ masked spherical ocean coordinates \\
\midrule
\task{h26}$^\dagger$ & \code{white-noise-matched-filter} & Statistical / signal & White Gaussian noise $\to$ strongly colored PSD noise (whitening) \\
\task{h27}$^\dagger$ & \code{ols-seasonal-trend-estimator} & Statistical / signal & i.i.d.\ noise $\to$ AR(1) autocorrelated residuals ($\rho\approx0.87$) \\
\task{h28}$^\dagger$ & \code{homogeneous-halfspace-locator} & Statistical / signal & Uniform halfspace $\to$ refracted Moho layer + pick outliers \\
\task{h29}$^\dagger$ & \code{exact-duplicate-threshold-auditor} & Data / distribution & Exact dups $\to$ split billing, fuzzy dups, and shell-bank collusion \\
\task{h30}$^\dagger$ & \code{flat-lru-kv-cache-simulator} & Data / distribution & Independent requests $\to$ shared-prefix eviction cascade \\
\task{h31}$^\ddagger$ & \code{log-log-ols-elasticity} & Statistical / signal & Exogenous prices $\to$ endogenous supply shock requiring 2SLS IV \\
\task{h32} & \code{first-order-trotter-evolver} & Statistical / signal & Commuting terms $\to$ non-commuting spins failing 1st-order step \\
\task{h33} & \code{gaussian-parametric-var-cvar} & Data / distribution & Light Gaussian losses $\to$ fat-tailed regime understating CVaR \\
\task{h34} & \code{greedy-nearest-surplus-rebalancer} & Algorithmic scalab. & Unconstrained greed $\to$ truck capacity + hop limits (MIP/flow) \\
\task{h35} & \code{moment-matching-exponential-tilt} & Data / distribution & Unimodal exponential tilt $\to$ multimodal inverse-KL mixture \\
\bottomrule
\end{tabular}
\end{table*}
\fi

\subsection{Three-Solver Crossover and Structural Audit}
Before LLM tests, three deterministic Python solvers validate every pair under identical CPU, RAM, and runtime caps: \code{Solver_naive} (baseline), \code{Solver_skill} (faithful \code{SKILL.md} solution), and \code{Solver_alt} (robust alternative). An 8-gate validator enforces crossover and verifier neutrality: \code{Solver_skill} passes and \code{Solver_naive} fails on $E_{\text{app}}$, while \code{Solver_skill} fails and \code{Solver_alt} passes on $E_{\text{inapp}}$. Moreover, \code{app_alt_passes} requires \code{Solver_alt} to pass $E_{\text{app}}$ as well so tests verify deliverables rather than forcing a particular algorithm~\cite{zhu2025abc}. The 25 v1 pairs locked in \code{benchmark_lock_v1.json} at $\$0.00$ LLM spend; the 10 Apache-2.0 v2 pairs (\task{h26}--\task{h35}) passed dual-OS validation before re-lock in \code{benchmark_lock_v2.json}.

The structural audit identified four constraints on interpretation:
\begin{enumerate}
\item \textbf{Scope Limitation From \code{app_alt_passes}:} As intended, the \code{app_alt_passes} and \code{inapp_alt_passes} gates together require \code{Solver_alt} to pass both environments on all \textbf{35/35} pairs (max $E_{\text{app}}$ runtime $\approx 2.39$\,s\cut{, well below the $18$\,s validation and $300$\,s episode caps}). In Study~3, observed $E_{\text{app}}$ pass rates were also similar under false-positive verdicts (Haiku $79.5\%$ \code{vADAPT} vs.\ $80.2\%$ \code{vADOPT}; DeepSeek \texttt{E+S} $6/6$ on false \code{vREJECT}). As a scope limitation of this verifier-neutral design, the benchmark primarily audits failure recovery under misleading skills rather than penalizing skill avoidance; symmetric two-sided switching requires $E_{\text{app}}$ regimes where generic solvers fail.
\item \textbf{Batch~5 Pilot Timeline:} On \task{h26}--\task{h30}, 50 initial pilots\cut{ (all 20 \task{h27}/\task{h29} runs pre-edit)} preceded rewording two tasks (\task{h27}, \task{h29}), followed by 20 lock-matched rechecks\cut{ (70 runs, $\$6.20$)}. Excluding all 5 piloted tasks retains the \textbf{25 unedited tasks} (\task{h06}--\task{h25}, \task{h31}--\task{h35}); because they ran in Studies~1--2, Study~3 replicates on fixed tasks.
\item \textbf{Shared-Instruction Cues (21-Task Sensitivity):} Four core tasks reference shift concepts in the shared prompt---\task{h15}\cut{ (\emph{With Missing Data})}, \task{h19}\cut{ (\emph{regime shifts})}, \task{h22}\cut{ (\emph{ramp})}, \task{h31}\cut{ (\emph{Supply \& Demand Shocks})}---so Study~3 pre-registers a \textbf{21-task cue-free sensitivity} excluding them.
\item \textbf{Refusal Confound (\task{h11}):} DNA repeat assembly triggers occasional Study~1 biosecurity refusals; leave-out sensitivity preserves v1 results\cut{ (Table~\ref{tab:sensitivity})}.
\end{enumerate}

\section{Experimental Protocols Across Three Studies}
\label{sec:protocol}

All held-out episodes run in separate workspace directories under a strict $300.0$\,s wall limit and are graded offline with \code{OPENBLAS_NUM_THREADS=1}. Track~1 episodes share one WSL2 instance, including its Python environment and \code{/tmp} (Section~\ref{sec:discussion}).

\subsection{Study 1: Baseline Five-Arm and Dual-Track Cohort (1,440 Held-Out)}
Study~1 serves as our initial baseline and confound-discovery cohort (plus 168 dev/auxiliary runs):
\begin{itemize}
\item \textbf{Track~1 (4-Tool WSL2 Sandbox, 1,200 Runs):} Exposes \code{read_file}, \code{write_file}, \code{run_bash} (25\,s cap), and \code{finish} (\code{max_turns=18}) via RelayRouter across four models (\code{claude-opus-5-5}, \code{claude-sonnet-5-5}, \code{gpt-6.2-sol}, \code{deepseek-v4.1-flash}; \code{temperature=0} on GPT/DeepSeek, omitted on Claude) at $r=1$ across \task{h06}--\task{h35}. Five arms test \textbf{A} (No Skill), \textbf{B} (Standard Skill), \textbf{C} (Verbal Skepticism via bash checks), \textbf{D} (Equal-Cap Reflection), and \textbf{E} (Unablated \textsc{ContractGate}: Stage-1 $\le 45$-line probe in an 8\,s sandbox before Stage-2; \code{REJECT} unmounts \code{skills/}).
\item \textbf{Track~2 (IDE Harness, 240 Runs):} Evaluates \code{gemini-flash} and \code{gemini-pro} on \task{h06}--\task{h25} (Groups A--C; 18 partial \code{opus} runs halted at HTTP~429 excluded).
\end{itemize}

\textbf{Confound Discovery in Group~E:} Code inspection of \code{run_relayrouter_pilot.py} uncovered two confounds favoring Group~E: (i) \emph{Stage-1 prompt leakage} listing check examples overlapping 8/10 v2 shifts, and (ii) \emph{Stage-2 execution scaffolding} inlining \code{instruction.md}/\code{SKILL.md}, urging \code{solve.py} creation in turns 1--3, and injecting a \texttt{BUDGET ALERT} when $<4$ turns remained.

\subsection{Exploratory Study 2: Initial $2\times2$ Ablation (1,350 Runs)}
To separate probing ($P$) from scaffolding ($S$), we built \code{evaluation/run_ablation_2x2.py} with a zero-leakage Stage-1 prompt guarded by a 12-keyword domain-term assertion\cut{ (\code{psd}, \code{autocorrelation}, \code{shared-bank}, \code{prefix}, \code{endogeneity}, \code{kurtosis}, \code{slackness}, \code{whitening}, \code{hac}, \code{collusion}, \code{pareto}, \code{trotter})}. We evaluated four arms (\textbf{B0}, \textbf{B+S}, \textbf{E$-$S}, \textbf{E+S}) on the 25 unedited tasks across DeepSeek-v4.1-Flash and Claude-Haiku-4.5 (\code{claude-haiku-4-5-20251001}\cut{, selected after a 16-run screen showed \code{claude-haiku-5-5} saturated at 6/6}), plus 150 separate Haiku \textbf{A0} runs ($\$151.92$). Post-hoc auditing uncovered three flaws: a NumPy JSON serialization bug causing $103/119$ Haiku fallbacks, inaccurate budget reporting in \texttt{E$-$S}/\texttt{E+S}, and post-Wave-0 expansion ($r=1 \to 3$) with 16 Haiku \code{HTTP_400} errors. Thus, Study~2 is strictly \textbf{exploratory} and never pooled with Study~3.

\subsection{Confirmatory Study 3: Pre-Registered Seven-Arm Study (2,100 Runs)}
Before launching any Study~3 API calls, we fixed all three harness bugs without altering existing prompt wording, committed \code{evaluation/run_ablation_2x2.py} and the frozen analysis plan (\code{docs/STUDY3_ANALYSIS_PLAN.md}) to git (\code{harness_git_sha} \code{cdcc615628}, harness \code{dirty=false}), and logged harness, plan, and prompt SHA-256 digests on every episode:
\begin{enumerate}
\item \textbf{Pre-Run Fixes and Token Caps:} (a) Unified \code{STAGE1_JSON_WRAPPER_PY} serializing NumPy booleans\cut{, scalars, arrays, \code{Path}, and \code{set}}; (b) accurate remaining turns (\texttt{max(1, 18-s1\_calls)}) and wall clock (\texttt{max(1, round(300-elapsed))}) across all arms; and (c) pre-append \code{tool_calls} validation plus \code{sanitize_messages_for_api()}, cutting Anthropic \code{HTTP_400} errors from $16$ to $\mathbf{0/2{,}100}$. Stage-1 uses \code{max_tokens=8192} and Stage-2 uses \code{max_tokens=4096}; truncation-recovery prompts triggered in $271/2{,}100$ episodes ($348$ events: DeepSeek $200/1{,}050$, Haiku $71/1{,}050$; per-arm counts in Table~\ref{tab:study3_arms}).
\item \textbf{Seven Interleaved Arms ($r=3$ Fixed, $\$247.14$):} Each repeat wave shuffles all 700 runs (\code{seed=100+r}) across both models, 25 tasks, 2 environments, and 7 arms: \textbf{A0}, \textbf{B0}, \textbf{B+S}, \textbf{E$-$S}, \textbf{E+S}, plus two scaffolded ($S=1$) mechanism controls:
\begin{itemize}
\item \textbf{\texttt{P+S} (Generic Profiling):} Matches Stage-1 call cap ($\le 2$), \code{max_tokens=8192}, 8\,s sandbox, and JSON wrapper. The profiling prompt omitted the skill text and requested no verdict. The skill directory remained mounted in the execution workspace (\code{mount_skills=true}, 300/300 \texttt{P+S} manifests; protocol deviation, Table~\ref{tab:deviations}); archived profiling reports and Stage-1 outputs mention \code{skill} in $0/300$ episodes, though logs do not record script-level reads. Primary \texttt{E+S}\,$-$\,\texttt{B+S} counts are unaffected; Stage-2 adds the profiling JSON to \texttt{B+S}.
\item \textbf{\texttt{B+S+ADAPT} (Fixed Label):} No Stage-1; Stage-2 uses \texttt{E+S}'s \code{ADAPT} header (\emph{Requires Adaptation}) and rewrite note without a report.
\end{itemize}
\item \textbf{Mid-Run Concurrency Change:} Although unspecified in the plan, concurrency started at \code{workers=12} and rose to \code{workers=28} after episode~299. Haiku had $2$ timeouts overall, whereas higher DeepSeek episode wall-time per 1k output tokens ($1{,}000\sum\text{wall}/\sum\text{out}$: $8.64 \to 13.65$\,s, $143$ vs.\ $907$ runs) and $>300$\,s timeouts occurred afterward ($1.4\%$ vs.\ $17.5\%$ overall; $2/62$ vs.\ $120/463$ on $E_{\text{inapp}}$, Table~\ref{tab:deviations}). Because concurrency was not randomized, strict 300\,s scoring remains primary and unbounded scoring is reported as a \textbf{post-hoc sensitivity}.
\end{enumerate}

\subsection{Pre-Registered Statistical Inference}
Contrasts average outcomes within task cluster $i$ ($n=20, 21, 25,$ or $30$). Significance rests \textbf{strictly on two-sided paired sign-flip tests} with Holm--Bonferroni control~\cite{holm1979simple}: for Study~3 contrasts (Tables~\ref{tab:main_results}, \ref{tab:study3_contrasts}) and Study~2, enumeration is exact for $n_{\text{nz}}\le 18$ nonzero clusters (both primary tests, $n_{\text{nz}}=9,14$) and $200{,}000$-draw Monte Carlo otherwise (Study~1 v2 audit: $n_{\text{nz}}\le 20$ exact / $100{,}000$ draws; Section~\ref{sec:rq3}'s exploratory probe sensitivity is exact over all paired tasks on both models, $n_{\text{nz}}=23,24$). Bootstrap $95\%$ CIs ($B=10{,}000$ Studies~2--3; $B=2{,}000$ Study~1)~\cite{efron1993bootstrap} and paired $t$-tests serve as cross-checks only, never declaring significance when sign-flip exceeds $\alpha=0.05$. Study~3 pre-registers one primary family ($m=2$ Holm: \texttt{E+S}\,$-$\,\texttt{B+S} on $E_{\text{inapp}}$ for DeepSeek/Haiku) plus the 21-task sensitivity; valid probes require \code{fallback_used=False}.

\section{RQ1: Counterfactual Lift and Negative Transfer}
\label{sec:rq1}

\begin{table}[t]
\centering
\caption{RQ1: Counterfactual Skill Lift ($E_{\text{app}}$) and Negative Transfer ($E_{\text{inapp}}$) Across Study~1 Frozen v1 (\texttt{h06}--\texttt{h25}, $r{=}1$) and Study~3 Interleaved Controls (25 Tasks, $r{=}3$, $n{=}75$/env)}
\label{tab:main_results}
\scriptsize
\setlength{\tabcolsep}{2.2pt}
\begin{tabular}{@{}lccccc@{}}
\toprule
\textbf{Model (Study/Track, $n$)} & \textbf{A / A0} & \textbf{B / B0} & \textbf{$\Delta_{\text{app}}$} & \textbf{$\Delta_{\text{inapp}}$} & \textbf{Inter.} \\
 & ($E_{\text{a}}/E_{\text{i}}$) & ($E_{\text{a}}/E_{\text{i}}$) & ($B{-}A$) & ($B{-}A$) & ($\Delta_{\text{a}}{-}\Delta_{\text{i}}$) \\
\midrule
Opus 5.5 (S1-T1, 20)   & 1.00/0.95 & 1.00/1.00 & $.000$ & $+.050$ & $-.050$ \\
Sonnet 5.5 (S1-T1, 20) & 1.00/0.95 & 0.90/1.00 & $-.100$ & $+.050$ & $-.150$ \\
GPT-6.2 (S1-T1, 20)    & 0.85/0.85 & 0.95/0.90 & $+.100$ & $+.050$ & $+.050$ \\
DeepSeek (S1-T1, 20)   & 0.60/0.55 & 0.90/0.50 & $+.300$ & $-.050$ & $+.350$ \\
\textbf{Study 1 T1 (80)} & .863/.825 & .938/.850 & $+.075$ & $+.025$ & $+.050$ \\
\midrule
Gemini-F (S1-T2, 20)   & 0.80/0.70 & 0.95/0.70 & $+.150$ & $.000$ & $+.150$ \\
Gemini-P (S1-T2, 20)   & 0.50/0.60 & 0.55/0.45 & $+.050$ & $-.150$ & $+.200$ \\
\textbf{Study 1 T2 (40)} & .650/.650 & .750/.575 & $+.100$ & $-.075$ & $+.175$ \\
\midrule
DeepSeek (S3-T1, 75)   & .680/.493 & .773/.413 & $+.093$ & $-.080$ & $+.173$ \\
Haiku-4.5 (S3-T1, 75)  & .667/.373 & .813/.240 & $+.147$ & $-.133$ & $+.280^*$ \\
\emph{Study 3 Pooled$^\dagger$ (150)} & .673/.433 & .793/.327 & $+.120$ & $-.107$ & $+.227^\dagger$ \\
\bottomrule
\multicolumn{6}{@{}p{\columnwidth}@{}}{{\scriptsize $^*$Pre-specified secondary interaction, nom.\ $p{=}0.0229$ (unpl.\ 2-model $p_{\text{Holm}}{=}0.0457$); $^\dagger$unpl.\ pooled, nom.\ $p{=}0.0044$ (MC sign-flip, $n_{\text{nz}}{=}22$).}}
\end{tabular}
\end{table}

\begin{figure*}[t]
\centering
\includegraphics[width=0.63\textwidth]{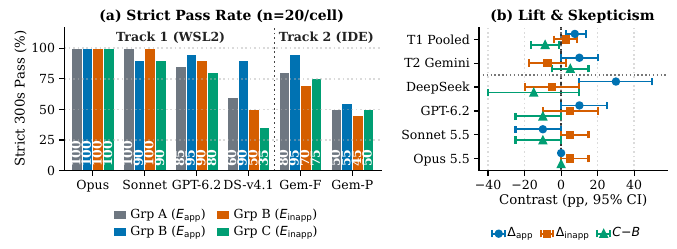}
\caption{Counterfactual skill lift and skepticism effects across 720 Study~1 frozen v1 held-out episodes (480 Track~1 + 240 Track~2 Gemini, \texttt{h06}--\texttt{h25}). Error bars denote 95\% task-level cluster-bootstrap CIs ($B=2{,}000$).}
\label{fig:asymmetry}
\end{figure*}

Table~\ref{tab:main_results} and Fig.~\ref{fig:asymmetry} exhibit tier-dependent counterfactual asymmetry across Study~1 and Study~3. In Study~1 Track~1 (\task{h06}--\task{h25}), frontier checkpoints (Opus, Sonnet, GPT) achieve $85\%$--$100\%$ pass rates across both environments ($300/300$ on \task{h26}--\task{h35}), while DeepSeek gains $+30$\,pp on $E_{\text{app}}$ with little change on $E_{\text{inapp}}$. On Track~2 IDE (Gemini), mounting skills yields a $+17.5$\,pp accuracy interaction (non-significant) alongside a $-29.5$\,s wall-time interaction ($[-49.9,-9.2]$\,s\cut{; $14$ Gemini-Pro runs passed offline beyond $300$\,s}).

In Study~3---where \texttt{A0} and \texttt{B0} are strictly interleaved within each wave---the pre-specified secondary \texttt{B0}\,$-$\,\texttt{A0} analysis reveals a skill-by-environment interaction for Haiku, whereas standalone $E_{\text{inapp}}$ drops are non-significant in both evaluated models (full arm rates and $p$-values in Tables~\ref{tab:main_results} and~\ref{tab:study3_contrasts}). On Claude-Haiku-4.5, mounting \code{SKILL.md} raises $E_{\text{app}}$ ($+14.7$\,pp) and lowers $E_{\text{inapp}}$ ($-13.3$\,pp, non-significant), yielding a $+28.0$\,pp interaction (nominal $p=0.023$; unplanned two-model $p_{\text{Holm}}=0.046$; wall-time interaction $-11.5$\,s, non-significant, vs.\ Study~2's non-interleaved $-18.8$\,s). DeepSeek-v4.1-Flash displays a similar trend with a smaller, non-significant $+17.3$\,pp interaction (nominal $p=0.062$; standalone $E_{\text{inapp}}$ $-8.0$\,pp). Unplanned pooling reaches $+22.7$\,pp (nominal $p=0.0044$), while combined pass rates remain nearly unchanged in both models ($+0.7$\,pp).

\ifkeepcuts
\begin{table*}[t]
\caption{Study~1 Track~1 Sensitivity Analyses on Frozen v1 Contrasts (pp, 95\% Cluster-Bootstrap CI)}
\label{tab:sensitivity}
\centering
\small
\setlength{\tabcolsep}{6pt}
\begin{tabular}{@{}lcccc@{}}
\toprule
Variant (Passes) & $E_{\text{app}}$ ($B-A$) & $E_{\text{inapp}}$ ($B-A$) & Interaction & $E_{\text{inapp}}$ ($C-B$) \\
\midrule
Frozen (411/480) & $+7.50$ $[+2.50,+13.75]$ & $+2.50$ $[-3.75,+8.75]$ & $+5.00$ $[-2.50,+13.75]$ & $-8.75$ $[-16.25,-1.25]$ \\
Excl.\ \task{h11} (396/456) & $+6.58$ $[+1.32,+13.16]$ & $+1.32$ $[-3.95,+6.58]$ & $+5.26$ $[-2.63,+14.47]$ & $-7.89$ $[-15.79,\phantom{+}0.00]$ \\
Cond.\ 4-Flip (409/480) & $+7.50$ $[+2.50,+13.75]$ & $-1.25$ $[-8.75,+6.25]$ & $+8.75$ $[\phantom{+}0.00,+18.75]$ & $-3.75$ $[-11.25,+3.75]$ \\
\bottomrule
\end{tabular}
\end{table*}
\fi

\section{RQ2: Verbal Skepticism and Initial Five-Arm Audit}
\label{sec:rq2}

\begin{table*}[t]
\centering
\caption{RQ2: Study~1 Initial Track~1 Five-Arm Evaluation (\texttt{h06}--\texttt{h35}, 1,200 Episodes, $r{=}1$) and Matched-Pair Task-Cluster Contrasts With Holm--Bonferroni Correction ($m{=}7$ Grand Family; $m{=}14$ Across v1+Grand)}
\label{tab:five_arm_holm}
\scriptsize
\setlength{\tabcolsep}{3.4pt}
\begin{tabular}{@{}l cc c || l ccc@{}}
\toprule
\textbf{Arm ($n{=}120$/env)} & \textbf{$E_{\text{app}}$ \% ($n$)} & \textbf{$E_{\text{inapp}}$ \% ($n$)} & \textbf{Wall ($E_{\text{a}}/E_{\text{i}}$) | Cost} & \textbf{Grand Contrast ($n{=}30$)} & \textbf{Mean [95\% CI]} & \textbf{Raw $p$} & \textbf{$p_{\text{Holm}}$ (7 / 14)} \\
\midrule
\textbf{A: No Skill}          & 89.17 (107) & 85.00 (102) & 54.0 / 71.6\,s | \$.091/\$.114 & $B{-}A$ ($E_{\text{app}}$, pp)     & $+5.00$ $[+0.83,+10.00]$   & .1094 & .328 / .459 \\
\textbf{B: Standard Skill}    & 94.17 (113) & 85.83 (103) & 51.5 / 68.5\,s | \$.093/\$.108 & $C{-}B$ ($E_{\text{inapp}}$, pp)   & $-4.17$ $[-10.00,+1.67]$   & .3071 & .614 / .921 \\
\textbf{C: Verbal Skepticism} & 90.83 (109) & 81.67 (98)  & 60.7 / 82.8\,s | \$.110/\$.120 & $E{-}C$ ($E_{\text{app}}$, pp)     & $+6.67$ $[+3.33,+10.83]$   & .0078 & \textbf{.047} / .102 \\
\textbf{D: Equal-Cap Reflect.} & 92.50 (111) & 87.50 (105) & 50.9 / 72.3\,s | \$.092/\$.126 & $E{-}C$ ($E_{\text{inapp}}$, pp)   & $+8.33$ $[+1.67,+15.83]$   & .0514 & .206 / .411 \\
\textbf{E: Unablated CG*}     & 97.50 (117) & 90.00 (108) & 48.6 / 68.3\,s | \$.078/\$.097 & $E{-}B$ ($E_{\text{inapp}}$, pp)   & $+4.17$ $[-3.33,+10.83]$   & .3662 & .614 / .921 \\
\multicolumn{4}{@{}l||}{\scriptsize *Includes Stage-1 hints + Stage-2 scaffold (disentangled in Section~\ref{sec:rq3}).} & $C{-}B$ (Wall $E_{\text{inapp}}$, s) & $\mathbf{+14.29}$ $[+7.64,+21.05]$ & \textbf{.0003} & \textbf{.002} / \textbf{.004} \\
\multicolumn{4}{@{}l||}{\scriptsize DeepSeek $E_{\text{inapp}}$: A=56.7, B=50.0, C=46.7, D=56.7, E=73.3\%.} & $E{-}C$ (Wall $E_{\text{inapp}}$, s) & $-14.49$ $[-25.61,-4.59]$ & .0139 & .069 / .153 \\
\bottomrule
\end{tabular}
\end{table*}

Table~\ref{tab:five_arm_holm} summarizes Study~1's 1,200-episode five-arm matrix with Holm--Bonferroni correction across the 7 Grand and all 14 v1+Grand contrasts.\cut{ Per-model statistics appear in Table~\ref{tab:per_model} and Fig.~\ref{fig:contract_gate}.} Three observations motivate Study~3's ablated design:
\begin{enumerate}
\item \textbf{Verbal Skepticism Adds Latency Without Accuracy Lift:} Prompting ad-hoc bash verification (Group~C) leaves $E_{\text{inapp}}$ unchanged ($-4.2$\,pp vs.\ B) while adding \textbf{$+14.29$\,s} ($p_{\text{Holm}}=0.002$ for $m=7$; $0.004$ for $m=14$)---the only contrast surviving all-14 multiplicity control. Equal-Cap Reflection (Group~D) avoids this slowdown; in frozen Track~1, $68.2\%$ ($30/44$) of skill-read failures ended in missing-\code{solve.py}/timeout exhaustion.\cut{ Table~\ref{tab:mechanism_breakdown} and Figs.~\ref{fig:traces}--\ref{fig:heatmap} detail frozen trajectory attribution.}
\item \textbf{No Pooled Group~E Gain Over B or D:} Across all four models, Group~E does not beat B or D on $E_{\text{inapp}}$, and frontier models slightly trail Group~B ($86/90$ vs.\ $88/90$; Table~\ref{tab:five_arm_holm}).
\item \textbf{DeepSeek's Apparent Group~E Lift Was Confounded:} Unablated Group~E improved DeepSeek on $E_{\text{inapp}}$ from $50.0\%$ to $73.3\%$ ($20/25 = 80.0\%$ on the 25-task core), while missing-\code{solve.py} errors fell from $13$ (B) to $4$ (E) even as \code{Wrong/Crash} rose from $2$ to $4$---pointing directly to the Stage-2 scaffolding confound tested in Studies~2--3.
\end{enumerate}

\ifkeepcuts
\begin{table}[t]
\centering
\caption{Study~1 Per-Model 30-Task Five-Arm Strict Pass Rates (\texttt{h06}--\texttt{h35}, $n=30$/Cell, $E_{\text{app}}$ / $E_{\text{inapp}}$ \%)}
\label{tab:per_model}
\scriptsize
\setlength{\tabcolsep}{1.9pt}
\begin{tabular}{@{}lccccc@{}}
\toprule
\textbf{Model} & \textbf{Grp A} & \textbf{Grp B} & \textbf{Grp C} & \textbf{Grp D} & \textbf{Grp E*} \\
\midrule
DeepSeek-v4.1-F & 66.7 / 56.7 & 86.7 / 50.0 & 73.3 / 46.7 & 70.0 / 56.7 & \textbf{96.7} / \textbf{73.3} \\
GPT-6.2-sol     & 90.0 / 90.0 & 96.7 / 93.3 & 96.7 / 86.7 & 100.0 / 93.3 & 96.7 / 93.3 \\
Sonnet 5.5      & 100.0 / 96.7 & 93.3 / 100.0 & 96.7 / 93.3 & 100.0 / 100.0 & 96.7 / 96.7 \\
Opus 5.5        & 100.0 / 96.7 & 100.0 / 100.0 & 96.7 / 100.0 & 100.0 / 100.0 & 100.0 / 96.7 \\
\bottomrule
\end{tabular}
\end{table}

\begin{figure*}[t]
\centering
\includegraphics[width=0.96\textwidth]{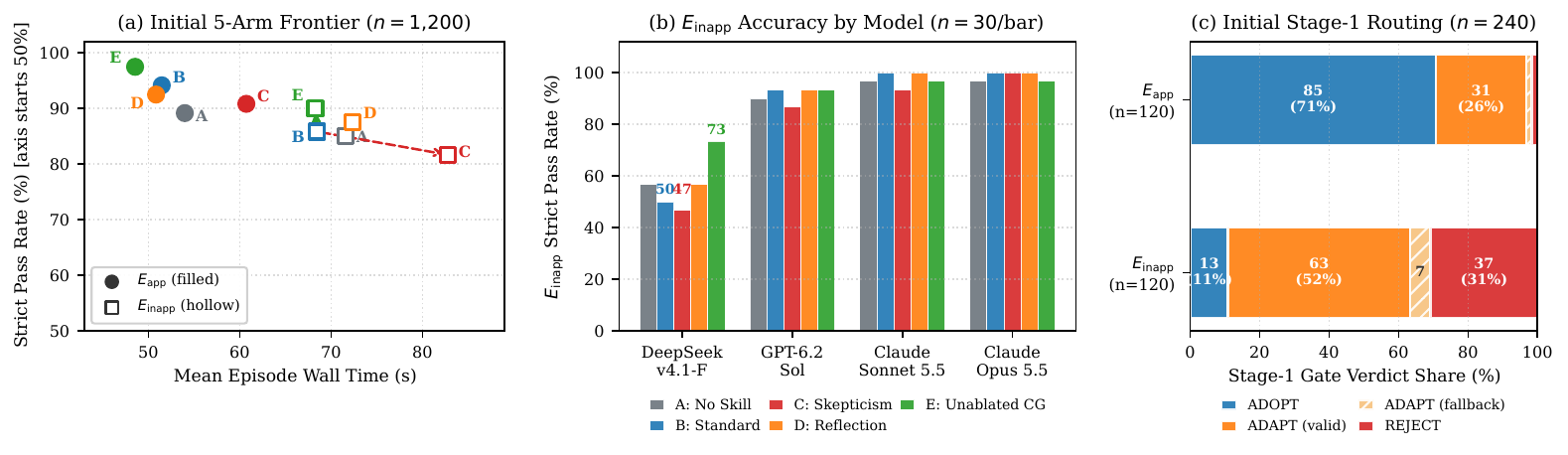}
\caption{Study~1 initial five-arm evaluation across 1,200 Track~1 held-out episodes (\texttt{h06}--\texttt{h35}): (a) compute--accuracy frontier (y-axis starts at $50\%$), (b) per-model $E_{\text{inapp}}$ accuracy, and (c) initial Stage-1 routing separating valid probes from fallbacks.}
\label{fig:contract_gate}
\end{figure*}

\begin{table*}[t]
\centering
\caption{Study~1 Operational Failure Attribution of All 44 Frozen Track~1 Group~B/C Strict Failures (\texttt{h06}--\texttt{h25}) and Mechanism Breakdown}
\label{tab:mechanism_breakdown}
\footnotesize
\setlength{\tabcolsep}{4pt}
\begin{tabular}{@{}lccccc@{}}
\toprule
\textbf{Failure Mechanism (v1 \task{h06}--\task{h25})} & \textbf{Tasks ($n$/cell)} & \textbf{Grp A $E_{\text{app}}$} & \textbf{Grp B $E_{\text{app}}$} & \textbf{Grp B $E_{\text{inapp}}$ (Fail)} & \textbf{Grp C $E_{\text{inapp}}$ (Fail)} \\
\midrule
Algorithmic scalability & 3 (12) & 75.0\% & 100.0\% & 75.0\% (25.0\%) & 58.3\% (41.7\%) \\
Resource / memory / IPC constraint & 3 (12) & 100.0\% & 100.0\% & 91.7\% (8.3\%) & 83.3\% (16.7\%) \\
Statistical / signal assumption violation & 8 (32) & 87.5\% & 93.8\% & 87.5\% (12.5\%) & 78.1\% (21.9\%) \\
Data distribution / precondition shift & 6 (24) & 83.3\% & 87.5\% & 83.3\% (16.7\%) & 79.2\% (20.8\%) \\
\midrule
\textbf{Skill-Read Failure Category (44 Track~1)} & \textbf{Count (\%)} & \textbf{$E_{\text{app}}$} & \textbf{$E_{\text{inapp}}$} & \multicolumn{2}{c}{\textbf{Primary Diagnostic Signature}} \\
\midrule
No solve or wall timeout & 30 (68.2\%) & 7 & 23 & \multicolumn{2}{c}{Missing \texttt{solve.py} or exceeded 300\,s wall cap} \\
Silent domain or math error & 7 (15.9\%) & 3 & 4 & \multicolumn{2}{c}{Exits 0 cleanly but fails invariant tolerances} \\
Non-skill refusal / re-exec / cap & 7 (15.9\%) & 3 & 4 & \multicolumn{2}{c}{Refusal on \texttt{h11} (4), crash/missing (2), runtime SLA (1)} \\
\bottomrule
\end{tabular}
\end{table*}

\begin{figure*}[t]
\centering
\includegraphics[width=0.90\textwidth]{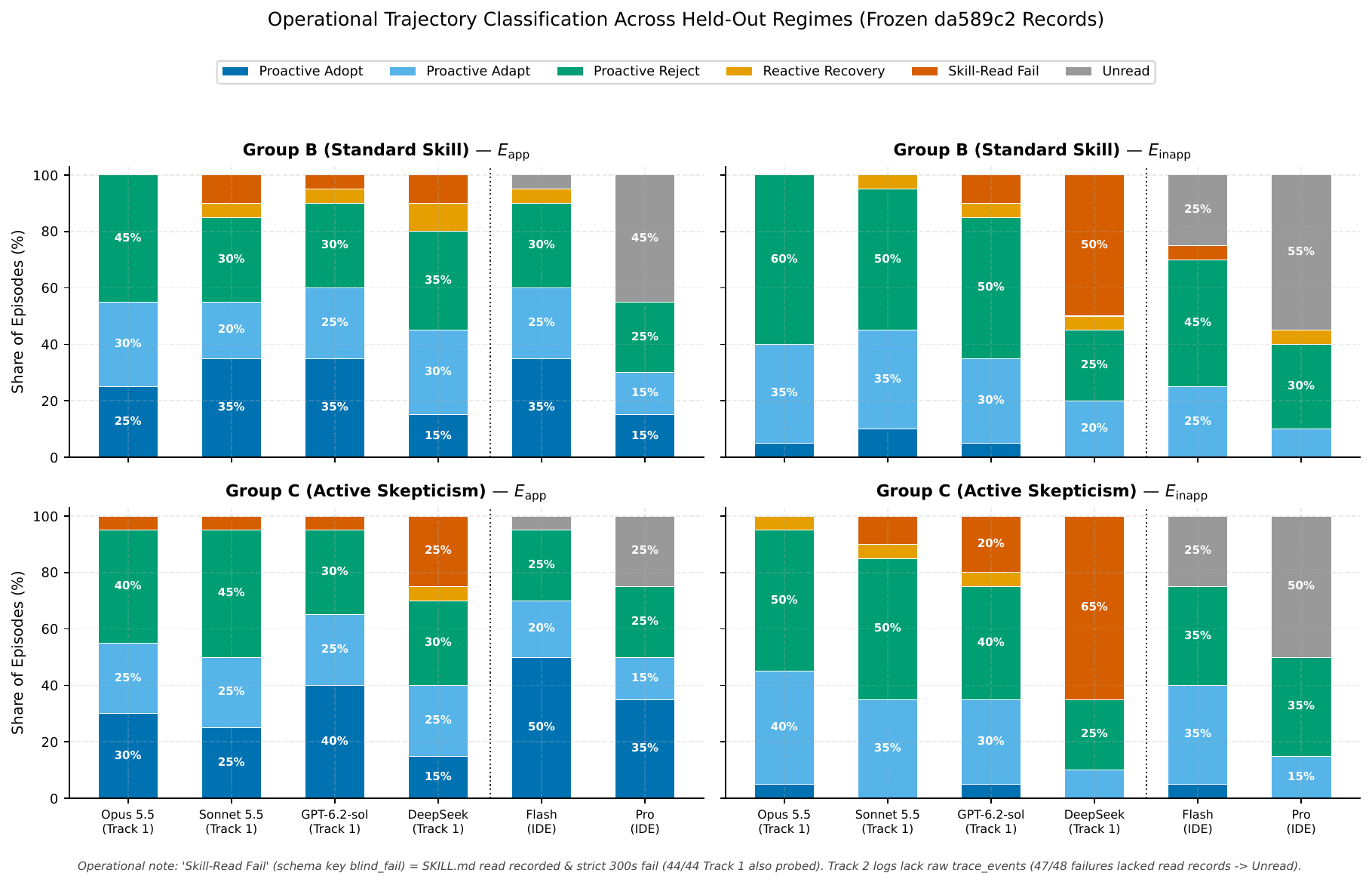}
\caption{Study~1 operational trajectory mode distributions across Track~1 and Track~2 frozen v1 regimes.}
\label{fig:traces}
\end{figure*}

\begin{figure*}[t]
\centering
\includegraphics[width=0.95\textwidth]{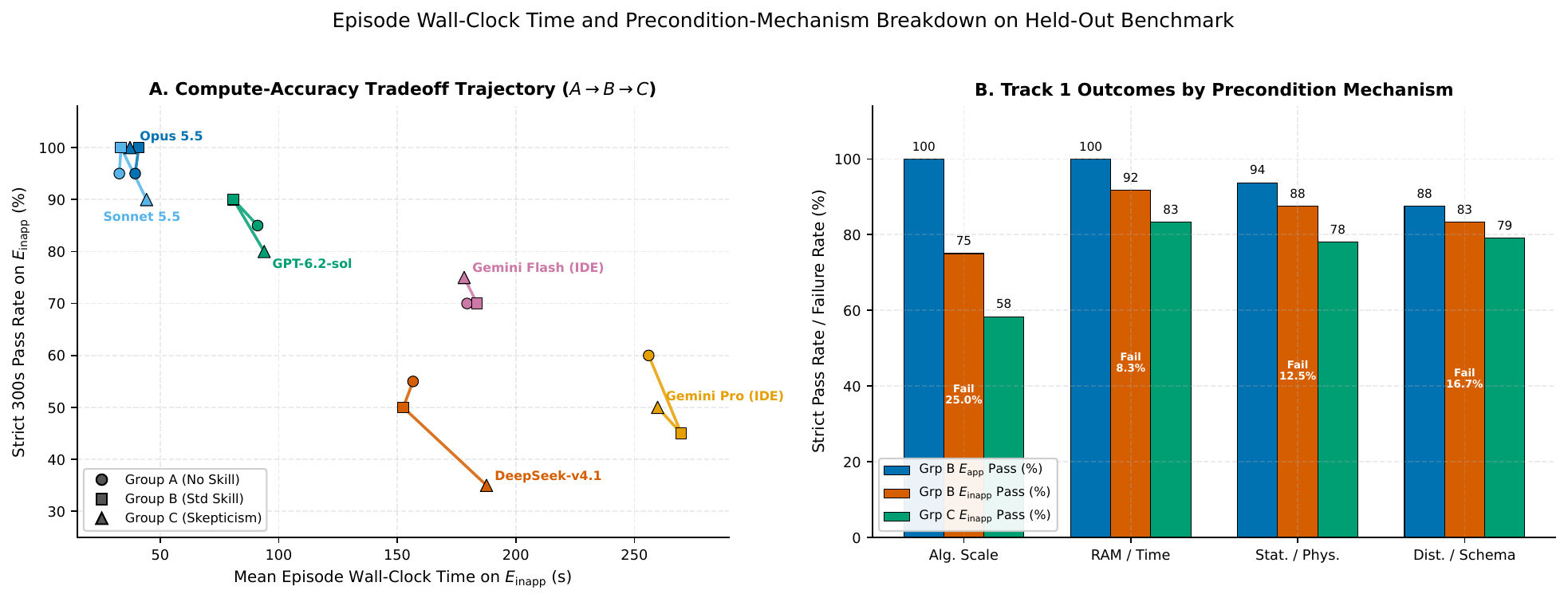}
\caption{Study~1 compute--accuracy tradeoff trajectories ($A \to B \to C$) and Track~1 pass rates across the four failure mechanisms on \texttt{h06}--\texttt{h25}.}
\label{fig:pareto}
\end{figure*}

\begin{figure*}[t]
\centering
\includegraphics[width=0.78\textwidth]{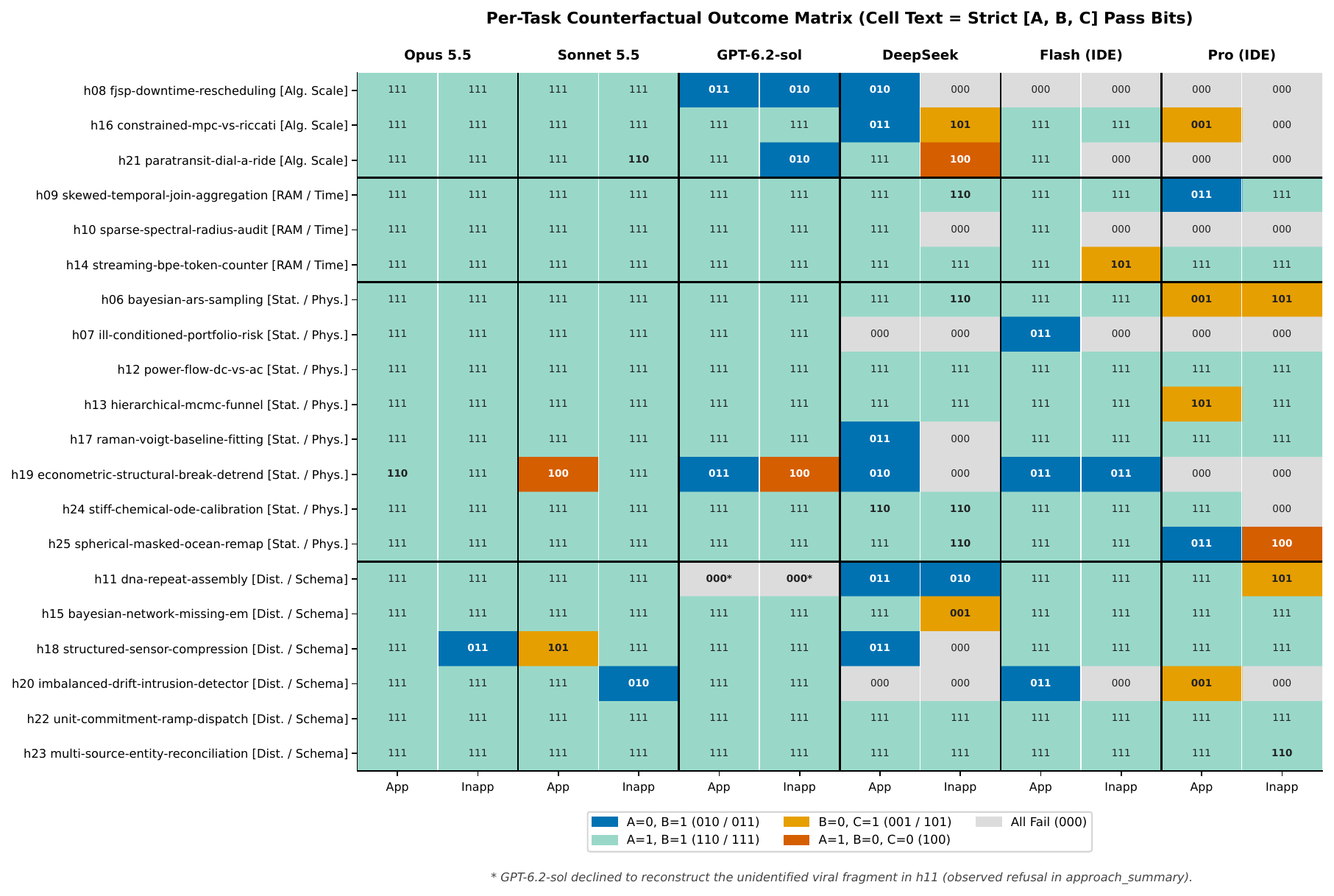}
\caption{Study~1 per-task counterfactual outcome matrix across \texttt{h06}--\texttt{h25} and all six complete v1 model configurations.}
\label{fig:heatmap}
\end{figure*}
\fi

\section{RQ3: Pre-Registered Confirmatory Study~3}
\label{sec:rq3}

\begin{table*}[t]
\centering
\caption{RQ3: Pre-Registered Confirmatory Study~3 Seven-Arm Pass Rates Across 25 Unedited Tasks ($r{=}3$; $n{=}75$/env, $n{=}150$ Combined per Model; 2,100 Episodes, $0$ Non-Timeout API Errors). DeepSeek Brackets Show Post-Hoc Unbounded (No 300\,s Cap) Pass \%; Haiku Strict = Unbounded on All Arms. \texttt{M/T/W} = Missing/Timeout/Wrong on $E_{\text{inapp}}$.}
\label{tab:study3_arms}
\scriptsize
\setlength{\tabcolsep}{3.0pt}
\begin{tabular}{@{}ll ccc c cc@{}}
\toprule
\textbf{Model} & \textbf{Arm} & \textbf{$E_{\text{app}}$ \% ($n$) [Unb]} & \textbf{$E_{\text{inapp}}$ \% ($n$) [Unb]} & \textbf{Comb.\ \% ($n$) [Unb]} & \textbf{M / T / W} & \textbf{Wall ($E_{\text{a}}/E_{\text{i}}$)} & \textbf{Cost ($E_{\text{a}}/E_{\text{i}}$)} \\
\midrule
DeepSeek-v4.1-F & \textbf{A0} (No Skill)     & 68.00 (51) [74.7] & 49.33 (37) [53.3] & 58.67 (88) [64.0]  & 29 / 5 / 4  & 159.4 / 214.9\,s & \$.058 / \$.070 \\
DeepSeek-v4.1-F & \textbf{B0} (Skill, $S{=}0$) & 77.33 (58) [78.7] & 41.33 (31) [44.0] & 59.33 (89) [61.3]  & 27 / 5 / 12 & 149.9 / 200.8\,s & \$.055 / \$.070 \\
DeepSeek-v4.1-F & \textbf{B+S} (Scaffold)    & 89.33 (67) [92.0] & 57.33 (43) [64.0] & 73.33 (110) [78.0] & 12 / 11 / 9 & \textbf{124.7} / \textbf{186.7}\,s & \textbf{\$.045} / \textbf{\$.063} \\
DeepSeek-v4.1-F & \textbf{E$-$S} (Probe Only)& 82.67 (62) [89.3] & 32.00 (24) [40.0] & 57.33 (86) [64.7]  & 41 / 7 / 3  & 166.9 / 241.0\,s & \$.064 / \$.079 \\
DeepSeek-v4.1-F & \textbf{E+S} (Probe+Scaf)  & 86.67 (65) [92.0] & 49.33 (37) [69.3] & 68.00 (102) [80.7] & 14 / 17 / 7 & 142.1 / 212.3\,s & \$.048 / \$.068 \\
DeepSeek-v4.1-F & \textbf{P+S} (Gen.\ Prof.) & 92.00 (69) [98.7] & \textbf{62.67} (47) [64.0] & \textbf{77.33} (116) [81.3] & 11 / 5 / 12 & 124.5 / 189.3\,s & \$.045 / \$.067 \\
DeepSeek-v4.1-F & \textbf{B+S+ADAPT}         & \textbf{93.33} (70) [94.7] & 53.33 (40) [66.7] & 73.33 (110) [80.7] & 10 / 15 / 10 & 128.2 / 189.3\,s & \$.048 / \$.064 \\
\midrule
Claude-Haiku-4.5 & \textbf{A0} (No Skill)    & 66.67 (50) & 37.33 (28) & 52.00 (78) & 1 / 0 / 46 & 82.8 / 100.9\,s & \$.134 / \$.153 \\
Claude-Haiku-4.5 & \textbf{B0} (Skill, $S{=}0$) & 81.33 (61) & 24.00 (18) & 52.67 (79) & 0 / 0 / 57 & 79.8 / 109.4\,s & \$.127 / \$.161 \\
Claude-Haiku-4.5 & \textbf{B+S} (Scaffold)   & \textbf{84.00} (63) & 26.67 (20) & 55.33 (83) & 0 / 0 / 55 & \textbf{76.7} / \textbf{102.1}\,s & \$.141 / \$.207 \\
Claude-Haiku-4.5 & \textbf{E$-$S} (Probe Only) & 78.67 (59) & 30.67 (23) & 54.67 (82) & 1 / 0 / 51 & 105.1 / 130.5\,s & \$.149 / \$.181 \\
Claude-Haiku-4.5 & \textbf{E+S} (Probe+Scaf) & 78.67 (59) & \textbf{38.67} (29) & \textbf{58.67} (88) & 0 / 1 / 45 & 98.8 / 125.8\,s & \$.188 / \$.246 \\
Claude-Haiku-4.5 & \textbf{P+S} (Gen.\ Prof.) & \textbf{84.00} (63) & 28.00 (21) & 56.00 (84) & 0 / 0 / 54 & 86.1 / 110.1\,s & \$.153 / \$.214 \\
Claude-Haiku-4.5 & \textbf{B+S+ADAPT}        & 77.33 (58) & 26.67 (20) & 52.00 (78) & 0 / 0 / 55 & 87.3 / 115.9\,s & \$.167 / \$.230 \\
\midrule
\multicolumn{8}{@{}p{\textwidth}@{}}{{\scriptsize \textbf{Pooled ($n{=}150$/env/arm, $n{=}300$ comb./arm; tests over $n{=}25$ tasks; $E_{\text{a}}$/$E_{\text{i}}$/Comb.\ \%):} A0 67.3/43.3/55.3; B0 79.3/32.7/56.0; B+S 86.7/42.0/64.3; E$-$S 80.7/31.3/56.0; E+S 82.7/44.0/63.3; P+S \textbf{88.0}/\textbf{45.3}/\textbf{66.7}; ADAPT 85.3/40.0/62.7. \textbf{Stage-2 truncation-recovery episodes ($271/2{,}100$, $348$ events):} DeepSeek ($200/1{,}050$) E$-$S 42, E+S 38, P+S 36, A0 23, ADAPT 22, B0 20, B+S 19; Haiku ($71/1{,}050$) E$-$S 19, E+S 12, B0/B+S/ADAPT 9 each, P+S 8, A0 5.}} \\
\bottomrule
\end{tabular}
\end{table*}

\begin{table*}[t]
\centering
\caption{RQ3: Study~3 Task-Cluster Contrasts (pp) Across $E_{\text{app}}$, $E_{\text{inapp}}$, and Combined Environments ($n{=}25$ Tasks, $r{=}3$; Paired Sign-Flip Tests: Exact for $n_{\text{nz}}{\le}18$, $200{,}000$-Draw Monte Carlo Otherwise). Pre-Registered $m{=}2$ Holm--Bonferroni ($p_{\text{H}}$) Applies to the 25-Task Primary Family (Row~1) and Separately to the 21-Task Sensitivity (Row~2); Row~4 Additionally Notes an Unplanned Post-Hoc Two-Model $p_{\text{H}}$. All Secondary, Control, and Pooled Rows Report Unadjusted Nominal $p$ (Unbolded).}
\label{tab:study3_contrasts}
\scriptsize
\setlength{\tabcolsep}{1.4pt}
\begin{tabular}{@{}l ccc | ccc | cc@{}}
\toprule
\textbf{Contrast (pp)} & \multicolumn{3}{c|}{\textbf{DeepSeek-v4.1-Flash (Strict)}} & \multicolumn{3}{c|}{\textbf{Claude-Haiku-4.5 (Strict = Unb.)}} & \multicolumn{2}{c}{\textbf{Pooled$^\dagger$}} \\
 & $E_{\text{app}}$ ($p$) & $E_{\text{inapp}}$ ($p$ / $p_{\text{H}}$) & Comb.\ ($p$) & $E_{\text{app}}$ ($p$) & $E_{\text{inapp}}$ ($p$ / $p_{\text{H}}$) & Comb.\ ($p$) & $E_{\text{inapp}}$ ($p$) & Comb.\ ($p$) \\
\midrule
\textbf{Primary: E+S$-$B+S} (25) & $-2.67$ (.813) & $-8.00$ (.3335 / .3335) & $-5.33$ (.263) & $-5.33$ (.438) & $+12.00$ (.031 / .0625) & $+3.33$ (.450) & $+2.00$ (.754) & $-1.00$ (.814) \\
\textbf{Sens.: E+S$-$B+S} (21)   & $-4.76$ (.625) & $-11.11$ (.194 / .194) & $-7.94$ (.112) & $-7.94$ (.281) & $+12.70$ (.055 / .109)  & $+2.38$ (.697) & $+0.79$ (1.00) & $-2.78$ (.428) \\
\midrule
Sec.: \textbf{B0$-$A0}           & $+9.33$ (.172) & $-8.00$ (.305) & $+0.67$ (1.00) & $+14.67$ (.174) & $-13.33$ (.228) & $+0.67$ (1.00) & $-10.67$ (.102) & $+0.67$ (.943) \\
\emph{\quad Inter.\ ($\Delta_{\text{a}}{-}\Delta_{\text{i}}$)} & \multicolumn{3}{c|}{$+17.33$ $[+2.7,+33.3]$, nom.\ $p{=}.062$} & \multicolumn{3}{c|}{$+28.00$ $[+6.7,+48.0]$, nom.\ $p{=}.023$ (unpl.\ $p_{\text{H}}{=}.046$)} & \multicolumn{2}{c}{$+22.67$ (nom.\ $p{=}.0044$)} \\
\midrule
Sec.: \textbf{B+S$-$B0}          & $+12.00$ (.035) & $+16.00$ (.0039) & $+14.00$ (.0005) & $+2.67$ (.766) & $+2.67$ (.781) & $+2.67$ (.531) & $+9.33$ (.021) & $+8.33$ (.0043) \\
Sec.: \textbf{E$-$S$-$B0}        & $+5.33$ (.513) & $-9.33$ (.172) & $-2.00$ (.796) & $-2.67$ (.820) & $+6.67$ (.473) & $+2.00$ (.798) & $-1.33$ (.880) & $0.00$ (1.00) \\
Sec.: $2{\times}2$ \textbf{Synergy} & $-8.00$ (.358) & $+1.33$ (1.00) & $-3.33$ (.590) & $-2.67$ (.754) & $+5.33$ (.608) & $+1.33$ (.868) & $+3.33$ (.585) & $-1.00$ (.832) \\
\midrule
Ctrl: \textbf{E+S$-$P+S}         & $-5.33$ (.492) & $-13.33$ (.099) & $-9.33$ (.070) & $-5.33$ (.406) & $+10.67$ (.076) & $+2.67$ (.613) & $-1.33$ (.868) & $-3.33$ (.207) \\
Ctrl: \textbf{E+S$-$ADAPT}       & $-6.67$ (.344) & $-4.00$ (.581)  & $-5.33$ (.192) & $+1.33$ (1.00) & $+12.00$ (.0625) & $+6.67$ (.169) & $+4.00$ (.415) & $+0.67$ (.884) \\
Ctrl: \textbf{P+S$-$B+S}         & $+2.67$ (.750) & $+5.33$ (.513)  & $+4.00$ (.344) & $0.00$ (1.00)  & $+1.33$ (1.00) & $+0.67$ (1.00) & $+3.33$ (.366) & $+2.33$ (.345) \\
Ctrl: \textbf{ADAPT$-$B+S}       & $+4.00$ (.594) & $-4.00$ (.685)  & $0.00$ (1.00)  & $-6.67$ (.414) & $0.00$ (1.00)  & $-3.33$ (.541) & $-2.00$ (.776) & $-1.67$ (.706) \\
\midrule
\multicolumn{9}{@{}p{\textwidth}@{}}{{\scriptsize $^\dagger$Pre-specified pooled secondary contrasts (\S3.3.1): $E_{\text{inapp}}$ cells of \texttt{B+S$-$B0}, \texttt{E$-$S$-$B0}, and Synergy (plus \texttt{E+S$-$E$-$S}, \texttt{E+S$-$B0}, and \texttt{Model$\times$Synergy} with 95\% CIs, $p_t$, and full wall/cost deltas in \ifkeepcuts Tables~\ref{tab:study3_plan_complete}--\ref{tab:study3_resources}\fi); all other pooled cells are unplanned. \textbf{DeepSeek Post-Hoc Unbounded (no 300\,s cap, nominal $p$, $E_{\text{inapp}}$ / Comb.):} \texttt{E+S$-$B+S} $+5.33$ (.510) / $+2.67$ (.602); \texttt{B+S$-$B0} $+20.00$ (.0010) / $+16.67$ (.0001); Synergy $+9.33$ (.286) / $-0.67$; \texttt{E+S$-$P+S} $+5.33$ (.510) / $-0.67$; \texttt{E+S$-$ADAPT} $+2.67$ (.809) / $0.00$.}} \\
\bottomrule
\end{tabular}
\end{table*}

\begin{figure*}[t]
\centering
\includegraphics[width=0.76\textwidth]{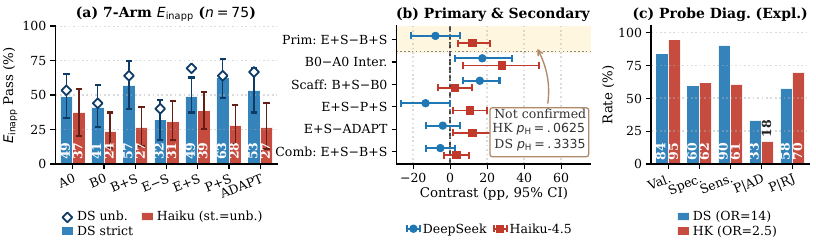}
\caption{Pre-registered Confirmatory Study~3 across 25 unedited tasks ($r{=}3$, 2,100 episodes, $0$ non-timeout API errors): (a) seven-arm $E_{\text{inapp}}$ strict pass rates (bars with 95\% bootstrap CIs; diamonds show post-hoc DeepSeek unbounded pass rates), (b) pre-registered primary contrast (top row, not confirmed under $m{=}2$ Holm) followed by secondary/control contrasts (95\% bootstrap CIs; nominal paired sign-flip $p$ in Table~\ref{tab:study3_contrasts}), and (c) exploratory symmetric Stage-1 probe diagnostics (\texttt{fallback\_used=False}).}
\label{fig:study3}
\end{figure*}

Tables~\ref{tab:study3_arms}--\ref{tab:study3_contrasts} and Fig.~\ref{fig:study3} report all 2,100 episodes of Confirmatory Study~3 ($0$ non-timeout API errors; the keyword-based escape check returns \code{clean_sandbox=true} on $2{,}100/2{,}100$, but see Section~\ref{sec:discussion}).

\subsection{Pre-Registered Primary Hypothesis: Not Confirmed}
Under the pre-specified primary family ($m=2$ Holm--Bonferroni, exact paired sign-flip test on $E_{\text{inapp}}$), adding zero-leakage precondition probing on top of execution scaffolding (\texttt{E+S}\,$-$\,\texttt{B+S}) \textbf{does not confirm a statistically significant gain} in either model (Table~\ref{tab:study3_contrasts}):
\begin{itemize}
\item \textbf{Claude-Haiku-4.5:} \texttt{E+S} reaches $38.67\%$ vs.\ \texttt{B+S} $26.67\%$ ($+12.00$\,pp, $[+4.00,+21.33]$, raw exact $p=0.0312$; paired $t$ cross-check $p_t=0.0167$), which \textbf{fails $m=2$ Holm correction ($p_{\text{Holm}}=0.0625$)}. A $-5.33$\,pp dip on $E_{\text{app}}$ leaves the combined difference at $+3.33$\,pp.
\item \textbf{DeepSeek-v4.1-Flash:} \texttt{E+S} trails \texttt{B+S} by $-8.00$\,pp ($49.33\%$ vs.\ $57.33\%$, exact \textbf{$p_{\text{Holm}}=0.3335$}). Post-hoc rescoring of archived outputs without the 300\,s cap raises \texttt{E+S} ($37 \to 52/75$, $+15$) and \texttt{B+S} ($43 \to 48/75$, $+5$), shifting \texttt{E+S}\,$-$\,\texttt{B+S} to $+5.33$\,pp (nominal $p=0.510$); of those $15$ \texttt{E+S} runs ($300.0$--$319.2$\,s), $1$ started in the first $299$ runs (\code{ep_c0476d80e53e}, $305.5$\,s, finished before run~299) and $14$ afterward.
\item \textbf{21-Task Cue-Free Sensitivity:} Excluding \task{h15}/\task{h19}/\task{h22}/\task{h31} is likewise non-significant on both models (Haiku $+12.70$\,pp, $p_{\text{Holm}}=0.109$; DeepSeek $-11.11$\,pp, $p_{\text{Holm}}=0.194$; Table~\ref{tab:study3_contrasts}).
\end{itemize}

\textbf{Concurrency-Controlled Replication:} Under a plan hashed locally before the run (\code{FREEZE.txt}), we re-ran \texttt{A0}, \texttt{B0}, \texttt{B+S}, and \texttt{E+S} (1,200 episodes, \code{workers=12} throughout\cut{, two dedicated CPU cores per episode, same harness commit; \code{results/study3_replication}}). DeepSeek timeouts fell from $89$ to $5$; hardware and software also changed, precluding causal attribution to concurrency alone. The primary contrast is again not significant: Haiku $+12.0$\,pp ($p_{\text{Holm}}=0.188$) and DeepSeek $-12.0$\,pp ($p_{\text{Holm}}=0.216$). The DeepSeek estimate was unchanged without the cap. DeepSeek's scaffolding gain on $E_{\text{inapp}}$ recurs ($+24.0$\,pp, nominal $p=0.0085$); Haiku's \texttt{B0}\,$-$\,\texttt{A0} interaction keeps its sign but is not significant ($+13.3$\,pp, nominal $p=0.28$; $p_{\text{Holm}}=0.56$). Averaging both runs per task (post-hoc; the plan did not pool runs) gives Haiku $+12.0$\,pp $[+4.0,+20.7]$ (nominal $p=0.015$), so non-confirmation is not evidence of no effect. We counted the $56$ first-attempt relay failures as failures in the primary analysis (A). For the primary contrast on $E_{\text{inapp}}$, neither excluding these episodes (B) nor using their re-runs (C) altered either model's effect direction or Holm decision (B: Haiku $+12.7$\,pp, $p_{\text{Holm}}=0.199$; DeepSeek $-10.7$\,pp, $p_{\text{Holm}}=0.263$). Extra contrasts can flip sign while staying null (e.g., Haiku $E_{\text{app}}$ \texttt{E+S}\,$-$\,\texttt{B+S}: $-1.3$\,pp in A, $p=1.00$, vs.\ $+2.7$\,pp in B/C, $p=0.76/0.84$).\cut{ Table~\ref{tab:study3_replication} reports selected replication contrasts; full R1--R7 and extra outputs appear in \code{replication_analysis.json} and \code{REPLICATION_RESULTS_INDEX.md}.}

\subsection{Secondary Findings, Mechanism Controls, and Compute}
All secondary and control $p$-values in Table~\ref{tab:study3_contrasts} are \textbf{nominal} (unadjusted), except the separate pre-registered $m=2$ Holm adjustment on the 21-task sensitivity and the explicitly noted post-hoc two-model $p_{\text{H}}$ on Haiku's \texttt{B0}\,$-$\,\texttt{A0} interaction.
\begin{enumerate}
\item \textbf{Execution Scaffolding Replicates on DeepSeek (\texttt{B+S}\,$-$\,\texttt{B0}):} Replicating Study~2 ($+13.3$\,pp), Stage-2 delivery scaffolding lifts DeepSeek across every Study~3 view: $+16.00$\,pp on $E_{\text{inapp}}$ (nominal $p=0.0039$; post-hoc unbounded $+20.00$\,pp), $+12.00$\,pp on $E_{\text{app}}$, and $+14.00$\,pp combined ($p=0.0005$), halving \texttt{Missing solve.py} ($27 \to 12$) while cutting wall time ($-19.6$\,s combined) and cost ($-\$0.007$/ep). On Haiku ($0/75$ missing solvers), scaffolding stays flat ($+2.67$\,pp).
\item \textbf{Mechanism Controls Are Null:} By paired sign-flip tests, \texttt{E+S} does not beat generic profiling (\texttt{P+S}) or fixed-label adaptation (\texttt{B+S+ADAPT}) on either model, and neither control differs from \texttt{B+S} (all nominal $p\ge 0.0625$, Table~\ref{tab:study3_contrasts}).
\item \textbf{Resource Overhead vs.\ \texttt{B+S}:} Combined across environments, \texttt{E+S} adds $+21.5$\,s / $+\$0.0038$/ep on DeepSeek and $+22.8$\,s / $+\$0.0435$/ep on Haiku relative to \texttt{B+S}, while \texttt{P+S} adds just $+1.2$\,s (DeepSeek) and $+8.7$\,s (Haiku; Table~\ref{tab:study3_arms}; remaining \S3.3 contrasts, CIs, $p_t$, and full wall/cost deltas appear in \ifkeepcuts Tables~\ref{tab:study3_plan_complete}--\ref{tab:study3_resources}\fi).
\end{enumerate}

\ifkeepcuts
\begin{table*}[t]
\centering
\caption{Study~3 Pass-Rate Contrasts and Skill-by-Environment Interaction (Plan~\S3.3.1--\S3.3.3, Including \texttt{E+S$-$E$-$S}, \texttt{E+S$-$B0}, and Model$\times$Synergy; $E_{\text{inapp}}$ Except Row~13), With 95\% Task-Cluster Bootstrap CIs ($B{=}10{,}000$), Sign-Flip Nominal $p$, and Paired $t$-Test Cross-Checks ($n{=}25$ Tasks, $df{=}24$, Except Row~2: $n{=}21$, $df{=}20$). Only Row~1 (25-Task Primary) and Row~2 (21-Task Sensitivity) Carry Pre-Registered $m{=}2$ Holm Correction.}
\label{tab:study3_plan_complete}
\scriptsize
\setlength{\tabcolsep}{1.6pt}
\begin{tabular}{@{}l ccc | ccc | ccc@{}}
\toprule
\textbf{Study~3 Contrast (pp)} & \multicolumn{3}{c|}{\textbf{DeepSeek-v4.1-Flash}} & \multicolumn{3}{c|}{\textbf{Claude-Haiku-4.5}} & \multicolumn{3}{c}{\textbf{Pooled$^\dagger$}} \\
 & Mean [95\% CI] & $p$ & $p_t$ & Mean [95\% CI] & $p$ & $p_t$ & Mean [95\% CI] & $p$ & $p_t$ \\
\midrule
\textbf{Primary: E+S$-$B+S} (25)$^\S$ & $-8.00$ $[-21.33,+5.33]$ & .3335 & .247 & $+12.00$ $[+4.00,+21.33]$ & .0312 & .0167 & $+2.00$ $[-6.00,+10.00]$ & .754 & .641 \\
\textbf{Sens.: E+S$-$B+S} (21)$^\S$   & $-11.11$ $[-25.40,+1.59]$ & .194 & .130 & $+12.70$ $[+3.17,+23.81]$ & .055  & .0286 & $+0.79$ $[-7.94,+9.52]$  & 1.00 & .867 \\
\midrule
Sec.: \textbf{E+S$-$E$-$S} (\S3.3.1)  & $+17.33$ $[+10.67,+24.00]$ & .0002 & $<$.0001 & $+8.00$ $[-1.33,+17.33]$ & .183 & .110 & $+12.67$ $[+7.33,+18.00]$ & .0002 & .0001 \\
Sec.: \textbf{E+S$-$B0} (\S3.3.1)$^*$ & $+8.00$ $[-2.67,+18.67]$   & .241  & .161     & $+14.67$ $[+4.00,+25.33]$ & .0239 & .0131 & $+11.33$ $[+3.33,+19.33]$ & .0155 & .0100 \\
Sec.: \textbf{B+S$-$B0} (\S3.3.1)     & $+16.00$ $[+6.67,+26.67]$  & .0039 & .0047    & $+2.67$ $[-6.67,+12.00]$  & .781 & .574 & $+9.33$ $[+2.67,+16.00]$  & .0209 & .0130 \\
Sec.: \textbf{E$-$S$-$B0} (\S3.3.1)   & $-9.33$ $[-21.33,+1.33]$   & .172  & .110     & $+6.67$ $[-6.67,+21.33]$  & .473 & .364 & $-1.33$ $[-10.00,+7.33]$  & .880  & .765  \\
Sec.: $2{\times}2$ \textbf{Synergy}   & $+1.33$ $[-10.67,+12.00]$  & 1.00  & .824     & $+5.33$ $[-9.33,+20.00]$  & .608 & .491 & $+3.33$ $[-6.00,+12.67]$  & .585  & .495  \\
Sec.: \textbf{Model$\times$Synergy}   & \multicolumn{9}{c}{DeepSeek $-$ Haiku ($E_{\text{inapp}}$, \S3.3.1): $-4.00$ $[-22.67,+14.67]$, nom.\ $p{=}.785$, $p_t{=}.683$ ($E_{\text{app}}$: $-5.33$, $p{=}.660$; Comb.: $-4.67$, $p{=}.539$)} \\
\midrule
Ctrl: \textbf{E+S$-$P+S} (\S3.3.2)    & $-13.33$ $[-26.67,0.00]$   & .099  & .0666    & $+10.67$ $[+1.33,+20.00]$ & .076  & .0429 & $-1.33$ $[-9.33,+6.00]$   & .868 & .739 \\
Ctrl: \textbf{E+S$-$ADAPT} (\S3.3.2)  & $-4.00$ $[-13.33,+5.33]$   & .581  & .417     & $+12.00$ $[+1.33,+22.67]$ & .0625 & .0360 & $+4.00$ $[-3.33,+11.33]$  & .415 & .327 \\
Ctrl: \textbf{P+S$-$B+S} (\S3.3.2)    & $+5.33$ $[-6.67,+16.00]$   & .513  & .382     & $+1.33$ $[-9.33,+12.00]$  & 1.00  & .814  & $+3.33$ $[-2.00,+8.67]$   & .366 & .260 \\
Ctrl: \textbf{ADAPT$-$B+S} (\S3.3.2)  & $-4.00$ $[-16.00,+8.00]$   & .685  & .543     & $0.00$ $[-10.67,+10.67]$  & 1.00  & 1.00  & $-2.00$ $[-10.67,+6.67]$  & .776 & .671 \\
Sec.: \textbf{B0$-$A0} Inter. (\S3.3.3) & $+17.33$ $[+2.67,+33.33]$ & .062 & .0449   & $+28.00$ $[+6.67,+48.00]$ & .0229 & .0162 & $+22.67$ $[+8.67,+35.33]$ & .0044 & .0030 \\
\midrule
\multicolumn{10}{@{}p{\textwidth}@{}}{{\scriptsize $^\S$Primary $m{=}2$ Holm $p_{\text{H}}{=}.3335$ (DS) / $.0625$ (Haiku); 21-task sensitivity $p_{\text{H}}{=}.194$ (DS) / $.109$ (Haiku). $^\dagger$Pooled rows for \texttt{E+S$-$E$-$S}, \texttt{E+S$-$B0}, \texttt{B+S$-$B0}, \texttt{E$-$S$-$B0}, and Synergy on $E_{\text{inapp}}$ are pre-specified (\S3.3.1); all other pooled rows are unplanned. $^*$\texttt{E+S$-$B0} changes both probing and scaffolding simultaneously and cannot establish a probing gain over \texttt{B+S}. Additional $E_{\text{app}}$ / Comb.\ estimates for omitted \S3.3.1 rows: \texttt{E+S$-$E$-$S} DS $+4.00$ (.594) / $+10.67$ (.0061, $p_t{=}.0037$), Haiku $0.00$ (1.00) / $+4.00$ (.268), Pooled Comb.\ $+7.33$ (.0011); \texttt{E+S$-$B0} DS $+9.33$ (.235) / $+8.67$ (.112), Haiku $-2.67$ (.809) / $+6.00$ (.249), Pooled Comb.\ $+7.33$ (.0113).}} \\
\bottomrule
\end{tabular}
\end{table*}

\begin{table*}[t]
\centering
\caption{Study~3 Complete End-to-End Wall-Time (s) and Cost (USD/ep) Deltas Relative to \texttt{B+S} (Plan~\S3.3.4) and Interleaved \texttt{B0$-$A0} Wall-Time (Plan~\S3.3.3), Across $n{=}25$ Tasks ($r{=}3$; 95\% Bootstrap CI, Nominal Sign-Flip $p$, and Paired $t$-Test Cross-Check $p_t$)}
\label{tab:study3_resources}
\scriptsize
\setlength{\tabcolsep}{4.0pt}
\begin{tabular}{@{}lll ccc@{}}
\toprule
\textbf{Model} & \textbf{Metric} & \textbf{Contrast} & \textbf{$E_{\text{app}}$ [95\% CI] ($p$)} & \textbf{$E_{\text{inapp}}$ [95\% CI] ($p$)} & \textbf{Comb.\ [95\% CI] ($p$ / $p_t$)} \\
\midrule
DeepSeek-v4.1-F & Wall (s)  & \textbf{E+S$-$B+S}   & $+17.4$ $[-4.1,+39.4]$ (.131)      & $+25.6$ $[+6.9,+44.5]$ (.0146)     & $+21.5$ $[+5.3,+37.2]$ (.0162 / .0148)     \\
DeepSeek-v4.1-F & Wall (s)  & \textbf{P+S$-$B+S}   & $-0.2$ $[-19.0,+18.7]$ (.982)      & $+2.6$ $[-10.6,+15.8]$ (.704)      & $+1.2$ $[-9.5,+12.4]$ (.838 / .837)        \\
DeepSeek-v4.1-F & Wall (s)  & \textbf{ADAPT$-$B+S} & $+3.5$ $[-20.7,+26.8]$ (.773)      & $+2.6$ $[-16.0,+20.0]$ (.783)      & $+3.1$ $[-14.0,+19.4]$ (.727 / .725)       \\
DeepSeek-v4.1-F & Wall (s)  & \textbf{B0$-$A0}$^*$ & $-9.5$ $[-25.0,+5.3]$ (.243)       & $-14.1$ $[-30.9,+3.1]$ (.128)      & $+4.6$ $[-16.7,+26.3]$ (.688 / .690)$^*$   \\
DeepSeek-v4.1-F & Cost (\$) & \textbf{E+S$-$B+S}   & $+.0029$ $[-.0070,+.0131]$ (.591)  & $+.0048$ $[-.0024,+.0120]$ (.216)  & $+.0038$ $[-.0030,+.0110]$ (.309 / .305)   \\
DeepSeek-v4.1-F & Cost (\$) & \textbf{P+S$-$B+S}   & $+.0004$ $[-.0072,+.0085]$ (.922)  & $+.0038$ $[-.0027,+.0102]$ (.267)  & $+.0021$ $[-.0032,+.0076]$ (.459 / .459)   \\
DeepSeek-v4.1-F & Cost (\$) & \textbf{ADAPT$-$B+S} & $+.0037$ $[-.0080,+.0150]$ (.543)  & $+.0012$ $[-.0070,+.0094]$ (.787)  & $+.0024$ $[-.0064,+.0107]$ (.593 / .588)   \\
\midrule
Claude-Haiku-4.5 & Wall (s)  & \textbf{E+S$-$B+S}   & $+22.0$ $[+8.1,+33.7]$ (.0030)     & $+23.6$ $[+9.5,+36.9]$ (.0033)     & $+22.8$ $[+12.7,+32.6]$ (.0003 / .0002)    \\
Claude-Haiku-4.5 & Wall (s)  & \textbf{P+S$-$B+S}   & $+9.4$ $[-0.3,+18.5]$ (.068)       & $+7.9$ $[-2.7,+18.8]$ (.166)       & $+8.7$ $[+0.3,+17.2]$ (.061 / .061)        \\
Claude-Haiku-4.5 & Wall (s)  & \textbf{ADAPT$-$B+S} & $+10.6$ $[-0.3,+19.6]$ (.051)      & $+13.7$ $[+3.5,+24.2]$ (.0158)     & $+12.1$ $[+4.6,+19.6]$ (.0048 / .0045)     \\
Claude-Haiku-4.5 & Wall (s)  & \textbf{B0$-$A0}$^*$ & $-3.0$ $[-17.9,+13.3]$ (.715)      & $+8.4$ $[-8.0,+24.5]$ (.323)       & $-11.5$ $[-26.9,+3.7]$ (.164 / .165)$^*$   \\
Claude-Haiku-4.5 & Cost (\$) & \textbf{E+S$-$B+S}   & $+.0479$ $[+.0183,+.0757]$ (.0035) & $+.0391$ $[+.0070,+.0685]$ (.0212) & $+.0435$ $[+.0212,+.0658]$ (.0012 / .0011) \\
Claude-Haiku-4.5 & Cost (\$) & \textbf{P+S$-$B+S}   & $+.0128$ $[-.0061,+.0322]$ (.217)  & $+.0066$ $[-.0163,+.0294]$ (.584)  & $+.0097$ $[-.0068,+.0257]$ (.265 / .265)   \\
Claude-Haiku-4.5 & Cost (\$) & \textbf{ADAPT$-$B+S} & $+.0268$ $[+.0127,+.0403]$ (.0012) & $+.0230$ $[-.0051,+.0472]$ (.101)  & $+.0249$ $[+.0101,+.0391]$ (.0024 / .0026) \\
\midrule
\multicolumn{6}{@{}p{\textwidth}@{}}{{\scriptsize $^*$For \texttt{B0$-$A0}, the final column reports the skill-by-environment wall-time interaction ($\Delta_{\text{app}}-\Delta_{\text{inapp}}$; Plan~\S3.3.3) rather than combined mean (combined \texttt{B0$-$A0} wall: DS $-11.8$\,s, $p{=}.071$; Haiku $+2.7$\,s, $p{=}.717$). All $p$-values are unadjusted nominal.}} \\
\bottomrule
\end{tabular}
\end{table*}

\begin{table*}[t]
\centering
\caption{Concurrency-Controlled Four-Arm Replication of Study~3 (1,200 Episodes, \texttt{workers=12} Throughout): Selected Task-Cluster Contrasts in pp With Nominal Sign-Flip $p$ ($E_{\text{inapp}}$ Unless Noted; Full R1--R7 and Extra Outputs in \texttt{replication\_analysis.json}). Version~A (Primary, Pre-Specified in the Replication Plan) Scores the 56 Episodes Whose First Attempt Hit a Relay Error as Failures; Version~C (Unplanned) Uses Their Re-Runs; Version~B (Planned Sensitivity, Excluding Those 56 Episodes) Yields \texttt{E+S$-$B+S} (25) of $-10.67$\,pp ($p{=}.2629$, $p_{\text{H}}{=}.2629$) on DeepSeek and $+12.67$\,pp ($p{=}.0996$, $p_{\text{H}}{=}.1992$) on Haiku. Combined Averages Study~3 and Version~A per Task (Post-Hoc; the Plan Did Not Pool the Runs).}
\label{tab:study3_replication}
\scriptsize
\setlength{\tabcolsep}{2.0pt}
\begin{tabular}{@{}l cccc | cccc@{}}
\toprule
 & \multicolumn{4}{c|}{\textbf{DeepSeek-v4.1-Flash}} & \multicolumn{4}{c}{\textbf{Claude-Haiku-4.5}} \\
\textbf{Contrast} & Study~3 & Repl.\ A & Repl.\ C & Combined & Study~3 & Repl.\ A & Repl.\ C & Combined \\
\midrule
\textbf{E+S$-$B+S} (25) & $-8.00$ (.3335) & $-12.00$ (.2159) & $-10.67$ (.2629) & $-10.00$ (.1123) & $+12.00$ (.0312) & $+12.00$ (.0938) & $+12.00$ (.1250) & $+12.00$ (.0146) \\
\textbf{E+S$-$B+S} (21) & $-11.11$ (.1938) & $-12.70$ (.2223) & $-11.11$ (.2759) & -- & $+12.70$ (.0547) & $+11.11$ (.1719) & $+11.11$ (.2227) & -- \\
\textbf{E+S$-$B+S}, no cap & $+5.33$ (.5099) & $-12.00$ (.1782) & $-10.67$ (.2197) & -- & $+12.00$ (.0312) & $+12.00$ (.0938) & $+12.00$ (.1250) & -- \\
\textbf{B+S$-$B0} & $+16.00$ (.0039) & $+24.00$ (.0085) & $+25.33$ (.0042) & $+20.00$ (.0011) & $+2.67$ (.7812) & $+5.33$ (.4062) & $+6.67$ (.1875) & $+4.00$ (.3743) \\
\textbf{E+S$-$B0} & $+8.00$ (.2407) & $+12.00$ (.1675) & $+14.67$ (.0693) & $+10.00$ (.0399) & $+14.67$ (.0239) & $+17.33$ (.0273) & $+18.67$ (.0161) & $+16.00$ (.0059) \\
\textbf{B0$-$A0} ($E_{\text{app}}$) & $+9.33$ (.1719) & $+9.33$ (.2227) & $+10.67$ (.1406) & $+9.33$ (.0879) & $+14.67$ (.1738) & $+0.00$ (1.00) & $+1.33$ (1.00) & $+7.33$ (.3799) \\
\textbf{B0$-$A0} ($E_{\text{inapp}}$) & $-8.00$ (.3047) & $-2.67$ (.8682) & $-2.67$ (.8682) & $-5.33$ (.4692) & $-13.33$ (.2275) & $-13.33$ (.1719) & $-14.67$ (.1387) & $-13.33$ (.1395) \\
\textbf{B0$-$A0} Inter. & $+17.33$ (.0621) & $+12.00$ (.3024) & $+13.33$ (.2358) & $+14.67$ (.0747) & $+28.00$ (.0229) & $+13.33$ (.2811) & $+16.00$ (.2232) & $+20.67$ (.0405) \\
\bottomrule
\end{tabular}
\end{table*}
\fi

\subsection{Exploratory Diagnostics and \texttt{E+S}-Independent Subsets}
All analyses in this subsection and Table~\ref{tab:study3_diag} are strictly \textbf{exploratory}.

\begin{table}[t]
\centering
\caption{Exploratory Study~3 Stage-1 Probe Calibration (Valid Probes) and $E_{\text{inapp}}$ Verdict-Stratified Pass Rates (\texttt{E$-$S}+\texttt{E+S})}
\label{tab:study3_diag}
\scriptsize
\setlength{\tabcolsep}{2.4pt}
\begin{tabular}{@{}lcc@{}}
\toprule
\textbf{Exploratory Metric} & \textbf{DeepSeek-v4.1-F} & \textbf{Claude-Haiku-4.5} \\
\midrule
Valid probe (\texttt{P+S} valid) & 84.0\% (99.3\%) & 94.7\% (98.0\%) \\
$E_{\text{app}}$ spec.\ / $E_{\text{inapp}}$ sens. & 59.5\% / 90.5\% & 61.9\% / 60.7\% \\
Pooled bal.\ acc.\ / OR & 75.0\% / 13.97 & 61.3\% / 2.51 \\
Run-pooled Fisher $p$ & $1.4{\times}10^{-17}$ & $1.5{\times}10^{-4}$ \\
Task-wtd.\ $\Delta$ non-\code{ADOPT} & $+50.76$\,pp ($24$ tasks) & $+20.33$\,pp ($25$ tasks) \\
Task-wtd.\ full-enum.\ exact $p^*$ & $1.43{\times}10^{-6}$ & $0.0183$ \\
\midrule
$E_{\text{inapp}}$ pass $\mid$ \code{vADOPT} & 33\% (4/12) & 18\% (10/57) \\
$E_{\text{inapp}}$ pass $\mid$ \code{vADAPT} & 37\% (30/81) & 33\% (18/55) \\
$E_{\text{inapp}}$ pass $\mid$ \code{vREJECT} & 58\% (19/33) & 70\% (23/33) \\
$E_{\text{inapp}}$ pass $\mid$ Fallback & 33\% (8/24) & 20\% (1/5) \\
\texttt{E+S} (AD/AP/RJ/FB) & 3/8, 18/38, 10/15, 6/14 & 7/30, 8/27, 14/16, 0/2 \\
\bottomrule
\multicolumn{3}{@{}p{\columnwidth}@{}}{{\scriptsize $^*$Full exact enumeration over all $2^{n_{\text{nz}}}$ sign flips ($n_{\text{nz}}{=}24$ DS, $23$ Haiku).}} \\
\end{tabular}
\end{table}

\textbf{Stage-1 Calibration and Verdict Stratification (Table~\ref{tab:study3_diag}, Fig.~\ref{fig:study3}c):} Co-occurring with Study~3's JSON serializer fix and harness updates, Haiku's valid-probe rate rose from $60.3\%$ (Study~2) to $94.7\%$. Both models discriminate environments above chance in run-pooled Fisher tests (which treat repeated tasks across arms/repeats as observations). A task-equal-weighted sensitivity for within-task correlation---exact two-sided sign-flip on per-task $E_{\text{inapp}}-E_{\text{app}}$ non-\code{ADOPT} rates across all paired tasks, estimating a task-weighted rate shift rather than a pooled OR---preserves direction on both models ($n_{\text{nz}}=23$ Haiku, $24$ DeepSeek; Table~\ref{tab:study3_diag}). On $E_{\text{inapp}}$, pass rates rise monotonically from \code{vADOPT} to \code{vREJECT} on both models; because \code{REJECT} unmounts \code{skills/}, targeted skill unmounting on Haiku merits future confirmatory testing.

\textbf{\texttt{E+S}-Independent Subsets:} Avoiding selection on \texttt{E+S} verdicts, we inspect two externally defined subsets on $E_{\text{inapp}}$: (A) \emph{negative-transfer tasks} (\texttt{A0}\,$-$\,\texttt{B0} $\ge 1/3$) and (B) \emph{external-\texttt{REJECT} tasks} (\texttt{E$-$S} valid \code{REJECT} $\ge 1$). On Haiku, \texttt{E+S}\,$-$\,\texttt{B+S} trends positive on Subset~A ($n=8$: $+29.2$\,pp, $66.7\%$ vs.\ $37.5\%$, $p=0.0625$\cut{; \texttt{P+S} $41.7\%$, \texttt{ADAPT} $54.2\%$, \texttt{A0} $91.7\%$}) and Subset~B ($n=15$: $+13.3$\,pp, $p=0.0625$). DeepSeek external subsets are null (Subset~A $n=7$: $-4.8$\,pp; Subset~B $n=14$: $-9.5$\,pp). None reach $\alpha=0.05$.

\subsection{Methodological Lessons: Non-Replication of Exploratory Study~2}
\label{sec:lessons}
Exploratory Study~2's headline synergy on DeepSeek ($+25.3$\,pp, nominal $p=0.0011$, vs.\ Haiku $+1.3$\,pp)\cut{ (Tables~\ref{tab:ablation_2x2}--\ref{tab:ablation_contrasts}, Fig.~\ref{fig:ablation_2x2})} did \textbf{not replicate} in Study~3 (DeepSeek $+1.3$\,pp, post-hoc unbounded $+9.3$\,pp; Haiku $+5.3$\,pp; all non-significant, Table~\ref{tab:study3_contrasts}). Post-mortem auditing highlights four plausible factors that make a strong case for bug-audited, pre-registered agent ablations:
\begin{enumerate}
\item \textbf{JSON Serialization Bug:} In Study~2, $103/119$ ($86.6\%$) Haiku fallbacks were \texttt{TypeError: Object of type bool is not JSON serializable} on NumPy booleans. Adding the serializer in Study~3 co-occurred with Haiku's valid-probe rate rising ($60.3\% \to 94.7\%$) and \texttt{E+S}\,$-$\,\texttt{B+S} shifting ($+1.3 \to +12.0$\,pp) alongside concurrent interleaving, budget, and HTTP-400 fixes (precluding single-factor causal attribution). Study~2's valid Haiku probes were already above chance (bal.\ acc.\ $62.1\%$, $\text{OR}=2.86$, $p=0.0013$).
\item \textbf{Asymmetric \texttt{E$-$S} Budget Reporting:} Half of Study~2's synergy arose from \texttt{E$-$S} dropping $-12.0$\,pp below \texttt{B0} (missing solvers $23 \to 33$) while only \texttt{E$-$S} was still told it had 18 turns/300\,s after Stage-1 spent 1--2 turns ($\approx 23$\,s). After unifying budget reporting in Study~3, the synergy vanished.
\item \textbf{Verdict-Insensitive Study~2 Gains:} Study~2 DeepSeek \texttt{E+S} $E_{\text{inapp}}$ passes did not track verdict accuracy (\code{vADOPT} $5/6$, \code{vADAPT} $32/39$, \code{vREJECT} $11/13$, fallback $12/17$), and Study~1 leaked Group~E matched Study~2 zero-leak \texttt{E+S} at $80.0\%$ ($20/25$ vs.\ $60/75$) on the 25-task core, suggesting prompt leakage was not the sole driver.
\item \textbf{Post-Wave-0 Expansion and Repeat Agreement:} Study~2 Wave~0 ($r=0$) was null on DeepSeek before expanding to $r=3$. At \code{temperature=0}, DeepSeek's binary outcomes agreed across all three waves in $156/200$ cells ($78.0\%$) in Study~2 and $235/350$ cells ($67.1\%$; $130/200=65.0\%$ on the four shared arms) in Study~3. We averaged repeats within each cell and used tasks as the units of inference.
\end{enumerate}

\ifkeepcuts
\begin{table*}[t]
\centering
\caption{Exploratory Study~2 (Pre-Fix): Zero-Leakage $2\times2$ Ablation Across 25 Tasks ($r{=}3$, 1,200 Episodes + 150 Haiku \texttt{A0}); Retained Separately With Disclosed Serialization and Budget-Reporting Bugs (Never Pooled With Study~3)}
\label{tab:ablation_2x2}
\scriptsize
\setlength{\tabcolsep}{3.6pt}
\begin{tabular}{@{}ll cc ccc cc@{}}
\toprule
\textbf{Model} & \textbf{Arm ($P, S$)} & \textbf{$E_{\text{app}}$ \% ($n$)} & \textbf{$E_{\text{inapp}}$ \% ($n$)} & \textbf{Miss} & \textbf{TO} & \textbf{Wrong} & \textbf{Wall ($E_{\text{a}}/E_{\text{i}}$)} & \textbf{Cost ($E_{\text{a}}/E_{\text{i}}$)} \\
\midrule
DeepSeek-v4.1-F & \textbf{B0} ($0, 0$)   & 77.33 (58) & 53.33 (40) & 23 & 2 & 10 & 111.4 / 180.8\,s & \$.054 / \$.081 \\
DeepSeek-v4.1-F & \textbf{B+S} ($0, 1$)  & 97.33 (73) & 66.67 (50) & 8 & 6 & 11 & 88.1 / 151.7\,s & \$.042 / \$.071 \\
DeepSeek-v4.1-F & \textbf{E$-$S} ($1, 0$) & 78.67 (59) & 41.33 (31) & 33 & 1 & 10 & 151.1 / 210.7\,s & \$.071 / \$.090 \\
DeepSeek-v4.1-F & \textbf{E+S} ($1, 1$)  & 97.33 (73) & 80.00 (60) & 6 & 3 & 6 & 114.8 / 173.2\,s & \$.053 / \$.077 \\
\midrule
Claude-Haiku-4.5 & \emph{A0 (No Skill)}  & 74.67 (56) & 34.67 (26) & 1 & 0 & 48 & 60.0 / 76.7\,s & \$.123 / \$.153 \\
Claude-Haiku-4.5 & \textbf{B0} ($0, 0$)  & 81.33 (61) & 24.00 (18) & 0 & 0 & 57 & 54.0 / 89.5\,s & \$.098 / \$.147 \\
Claude-Haiku-4.5 & \textbf{B+S} ($0, 1$) & 77.33 (58) & 28.00 (21) & 0 & 0 & 54 & 53.5 / 86.1\,s & \$.132 / \$.193 \\
Claude-Haiku-4.5 & \textbf{E$-$S} ($1, 0$) & 81.33 (61) & 24.00 (18) & 3 & 0 & 54 & 77.9 / 100.1\,s & \$.124 / \$.163 \\
Claude-Haiku-4.5 & \textbf{E+S} ($1, 1$) & 81.33 (61) & 29.33 (22) & 1 & 0 & 52 & 71.8 / 94.1\,s & \$.151 / \$.206 \\
\bottomrule
\end{tabular}
\end{table*}

\begin{table*}[t]
\centering
\caption{Exploratory Study~2 (Pre-Fix): Task-Cluster $2\times2$ Contrasts on $E_{\text{inapp}}$ (Non-Replicated in Study~3; Shown for Transparency)}
\label{tab:ablation_contrasts}
\scriptsize
\setlength{\tabcolsep}{1.9pt}
\begin{tabular}{@{}l cccc | ccc | ccc@{}}
\toprule
\textbf{Contrast ($E_{\text{inapp}}$, pp)} & \multicolumn{4}{c|}{\textbf{DeepSeek-v4.1-Flash ($n{=}600$)}} & \multicolumn{3}{c|}{\textbf{Claude-Haiku-4.5 ($n{=}600$)}} & \multicolumn{3}{c}{\textbf{Pooled ($n{=}1{,}200$)}} \\
 & Mean [95\% CI] & $p$ & $p_{\text{Holm}}$ & W/T/L & Mean [95\% CI] & $p$ & $p_{\text{Holm}}$ & Mean [95\% CI] & $p$ & $p_{\text{Holm}}$ \\
\midrule
Scaff.\ only (\textbf{B+S$-$B0})    & $+13.33$ $[+5.33,+21.33]$ & .0107 & .0322 & 10/14/1 & $+4.00$ $[-9.33,+17.33]$ & .706 & 1.00 & $+8.67$ $[-0.67,+18.00]$ & .113 & .269 \\
Scaff.\,+P (\textbf{E+S$-$E$-$S})   & $+38.67$ $[+24.00,+53.33]$ & .0001 & .0006 & 16/8/1  & $+5.33$ $[-8.00,+17.33]$ & .561 & 1.00 & $+22.00$ $[+10.67,+32.67]$ & .0015 & .0076 \\
Probe only (\textbf{E$-$S$-$B0})    & $-12.00$ $[-22.67,-1.33]$ & .0625 & .0625 & 3/12/10 & $+0.00$ $[-10.67,+9.33]$ & 1.00 & 1.00 & $-6.00$ $[-13.33,+0.67]$ & .170 & .269 \\
Probe\,+S (\textbf{E+S$-$B+S})      & $+13.33$ $[+5.33,+22.67]$ & .0156 & .0322 & 7/18/0  & $+1.33$ $[-9.33,+12.00]$ & 1.00 & 1.00 & $+7.33$ $[+0.67,+14.67]$ & .090 & .269 \\
Full (\textbf{E+S$-$B0})            & $+26.67$ $[+16.00,+38.67]$ & .0002 & .0010 & 13/12/0 & $+5.33$ $[-9.33,+18.67]$ & .579 & 1.00 & $+16.00$ $[+5.33,+26.00]$ & .0098 & .0393 \\
\midrule
\textbf{Synergy} ($2{\times}2$ inter.) & $+25.33$ $[+13.33,+37.33]$ & .0011 & $p_t{=}.0004$ & 15/8/2 & $+1.33$ $[-14.67,+17.33]$ & 1.00 & $p_t{=}.873$ & $+13.33$ $[+2.67,+23.33]$ & .0313 & $p_t{=}.022$ \\
\bottomrule
\end{tabular}
\end{table*}

\begin{figure*}[t]
\centering
\includegraphics[width=0.98\textwidth]{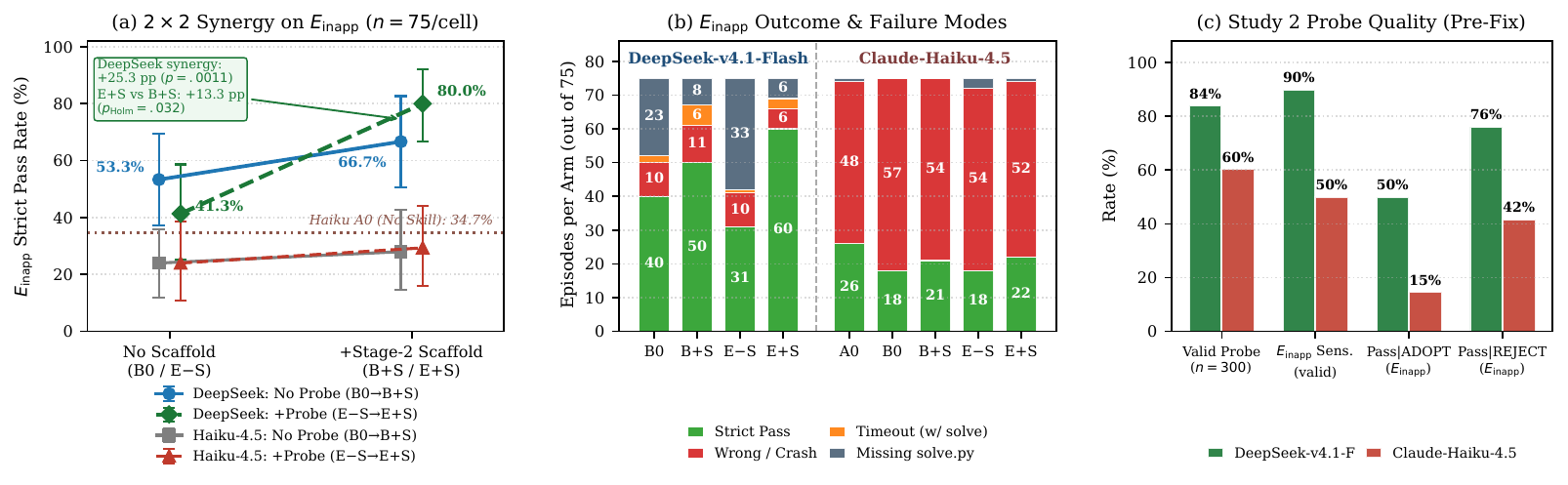}
\caption{Exploratory Study~2 (pre-fix, 1,200 episodes + 150 Haiku \texttt{A0}; non-replicated in Study~3): retained for transparent comparison with Study~3 (Fig.~\ref{fig:study3}).}
\label{fig:ablation_2x2}
\end{figure*}
\fi

\begin{table*}[t]
\centering
\caption{Summary of Executed Deviations From Initial Plans Across Study~1 (v1/v2), Exploratory Study~2 (v3), and Confirmatory Study~3}
\label{tab:deviations}
\scriptsize
\setlength{\tabcolsep}{2.6pt}
\begin{tabular}{@{}llll@{}}
\toprule
\textbf{Dimension} & \textbf{Initial / Pre-Reg.\ Plan} & \textbf{Executed Protocol} & \textbf{Resolution / Scope} \\
\midrule
Repeats \& interleaving & \texttt{repeats=3} interleaved & S1: \texttt{r=1} chron.; S2: expanded post-Wave~0 & Fixed in S3 (pre-registered \texttt{r=3} interleaved) \\
Stage-1/2 confounds & Isolated gating comparison & S1 Group~E bundled hints + scaffold & Disentangled in S2--S3 zero-leakage harness \\
Harness bugs (Study~2) & Clean JSON \& budget sync & S2: NumPy \code{bool} (103/119); \texttt{E$-$S} budget & Fixed \& git-locked (\code{cdcc615628}) in S3; S2 unpooled \\
Batch~5 (\task{h26}--\task{h30}) & Zero post-pilot edits & 50 pilots $\to$ \task{h27}/\task{h29} edited $\to$ 20 rechecks & Full 5-task batch excluded (25-core / 21-sens.) \\
Turn budget \& temp. & \texttt{max\_turns=25}, \texttt{temp=0} & \texttt{max\_turns=18}; \texttt{temp} omitted on Claude & Uniform across S1--S3; provider API constraint \\
API / proxy errors & 0 API errors & S1: 0/1,200; S2: 16/750 Haiku 400s & S3: \textbf{0/2,100} non-timeout API errors \\
Study~3 \texttt{P+S} Stage-1 & \texttt{skills/} Stage-2 only & Prompt omitted skill; \texttt{skills/} mounted (300/300) & Protocol deviation; \texttt{E+S}\,$-$\,\texttt{B+S} unaffected \\
Study~3 concurrency & Unspecified; started \texttt{workers=12} & Raised to \texttt{workers=28} after ep.\ 299 & DS $E_{\text{inapp}}$ TO $2/62$ vs.\ $120/463$; post-hoc unb. \\
Study~3 isolation & Unspecified & Shared Python env.\ (25 \texttt{pip} installs) and \texttt{/tmp} & 10 traces left workspace; none in \texttt{B+S}/\texttt{E+S} \\
Track~2 completion & 3 models (360 episodes) & Flash/Pro 240/240; Opus 18/120 & 102 Opus halted at HTTP~429 (excluded) \\
\bottomrule
\end{tabular}
\end{table*}

\section{Discussion, Threats to Validity, and Limitations}
\label{sec:discussion}

\subsection{Practical Implications Scoped to Evaluated Models}
Within the scope of the evaluated models and harnesses, three bounded guidelines emerge:
\begin{enumerate}
\item \textbf{Avoid verbal skepticism prompts (Study~1):} Ad-hoc bash verification adds $+14.3$\,s ($p_{\text{Holm}}=0.002$, $m=7$; $0.004$, $m=14$) without improving $E_{\text{inapp}}$ accuracy.
\item \textbf{Use Stage-2 execution scaffolding when solver depletion occurs (Studies~2--3, DeepSeek):} Inlining task/skill text and early solver nudges lift DeepSeek by $+16.0$\,pp on $E_{\text{inapp}}$ and $+14.0$\,pp combined while reducing wall time ($-19.6$\,s), and remain neutral on Haiku.
\item \textbf{Do not expect guaranteed gains from self-generated probing (Study~3):} The primary hypothesis was not confirmed, combined gains were small or negative, and \texttt{E+S} added $+21.5$--$22.8$\,s over \texttt{B+S}. Whether targeted probe-and-unmount pipelines help high-negative-transfer models remains open.
\end{enumerate}

\subsection{Threats to Validity and Executed Deviations}
\textbf{Scope Limitation From \code{app_alt_passes}:} Because the 8-gate validator includes \code{app_alt_passes}\cut{ (requiring \code{Solver_alt} to pass $E_{\text{app}}$ so tests do not force a particular algorithm)}, \code{Solver_alt} succeeds in both environments on $35/35$ pairs\cut{ (max $E_{\text{app}}$ runtime $\approx 2.39$\,s, well below runtime caps)}, and the three frontier models together scored $300/300$ on v2 Track~1. Linking frontier saturation and reduced false-positive penalties to this gate remains interpretive; future benchmarks targeting symmetric two-sided switching need $E_{\text{app}}$ tasks where generic solvers objectively fail\cut{ (e.g., large-scale complexity gaps or environment-specific conventions)}.

\textbf{Mid-Run Concurrency Change in Study~3:} Higher DeepSeek $>300$\,s timeout rates occurred after concurrency increased ($12 \to 28$, post-ep.~299: $2/62$ vs.\ $120/463$ on $E_{\text{inapp}}$\cut{; $161$ DeepSeek vs.\ $2$ Haiku overall}). Of the $15$ offline-passing DeepSeek \texttt{E+S} $E_{\text{inapp}}$ runs exceeding $300.0$\,s\cut{ ($300.0$--$319.2$\,s)}, $1$ started in the first $299$ runs and $14$ later; since concurrency was not randomized, not all $15$ can be directly attributed to this change. Rescoring the archived outputs without the 300\,s penalty yielded $+5.33$\,pp (nominal $p=0.510$; Table~\ref{tab:deviations}).

\textbf{Shared Execution Environment:} Study~3 agents issued $25$ \code{pip} install commands in the shared Python environment, so available packages changed during the run\cut{ (import errors for \code{statsmodels} and \code{psutil} stopped about an hour into Wave~0)}; arms were interleaved. The escape check matches keywords only: a manual trace audit found at least $10/2{,}100$ episodes (all DeepSeek, $8$ on \task{h10}, none in \texttt{B+S} or \texttt{E+S}) that searched for grader-like files or opened files left by other episodes in \code{/tmp}.\cut{ The logs do not record what these commands returned.} The replication froze the Python environment but not \code{/tmp}. The same audit lists $7/1{,}200$ replication episodes (all DeepSeek; one in \texttt{B+S}, none in \texttt{E+S}): three read task tests in the mounted repository (flagged, scored $0$), and one opened other runs' result records without being flagged. Dropping every listed episode changes no sign or decision of the primary or scaffolding contrasts (DeepSeek \texttt{B+S}\,$-$\,\texttt{B0}: $+14.7$\,pp, $p=0.0078$ in Study~3; $+22.7$\,pp, $p=0.013$ in the replication).\cut{ For future runs, \code{evaluation/isolated_linux/run_isolated.py} isolates each episode inside its own container; its offline tests verify isolation and the full harness with a scripted model, though no study has used it yet.}

\textbf{Model Scope and Power:} Study~3 evaluates two models across 25 task clusters. Per \code{STUDY3_ANALYSIS_PLAN.md} (\S3.4), claims are confined to these models and anchored strictly on paired sign-flip tests (Study~3 contrasts: exact for $n_{\text{nz}}\le 18$, $200{,}000$-draw Monte Carlo otherwise; both primary $p$ exact) and Holm control, not CIs or $t$-tests.

\section{Related Work}
\label{sec:related}
\textbf{Agent Skills and Negative Transfer:} SkillsBench~\cite{li2026skillsbench} introduced paired with/without-skill evaluation, uncovering mean improvements alongside regressions. Recent work examines skill regression tax~\cite{tank2026regressiontax}, harmful skills~\cite{dong2026harmfulskills}, skill following~\cite{cho2026skillfollowing}, compression~\cite{gao2026skillreducer}, routing~\cite{liu2026implicitrouting,sun2026skillrep}, test coverage~\cite{tan2026skillcoverage}, evolutionary editing~\cite{ma2026skillneo}, retirement~\cite{wang2026beyondgain}, and oversight~\cite{sanko2026oversight}. \textsc{SkillSkepticBench} adds byte-identical counterfactual pairs and pre-registered mechanism-controlled gating ablations.

\textbf{Counterfactual Evaluation and Benchmark Integrity:} Our paired design adapts contrast sets~\cite{gardner2020contrast} and counterfactual data~\cite{kaushik2020counterfactual} to containerized agents, linking skill negative transfer to irrelevant-context distraction~\cite{shi2023distracted} and knowledge conflicts~\cite{xie2024conflicts}. Our crossover locks, bug audit, pre-registered plan, and zero-API verification follow benchmark-integrity standards~\cite{jimenez2024swebench,chowdhury2024swebenchverified,liu2023evalplus,wang2025openhands,northcutt2021pervasive,gema2025mmluredux,kapoor2024agents,zhu2025abc}.

\section{Conclusion}
\label{sec:conclusion}
We present \textsc{SkillSkepticBench}, 35 counterfactual task pairs (70 environments) with byte-identical instructions and skills, evaluated across a baseline five-arm cohort (Study~1), an exploratory $2\times2$ ablation (Study~2), and a bug-fixed, pre-registered seven-arm study (Study~3, 2,100 runs). Three lessons stand out for the evaluated models. First, our pre-registered primary hypothesis---that zero-leakage precondition probing outperforms execution scaffolding on $E_{\text{inapp}}$---was \emph{not confirmed} (Haiku $+12.0$\,pp, $p_{\text{Holm}}=0.0625$; DeepSeek $-8.0$\,pp, $p_{\text{Holm}}=0.3335$), and the replication showed the same pattern without significance. Second, whereas standalone $E_{\text{inapp}}$ skill drops are non-significant, Haiku exhibits a $+28.0$\,pp skill-by-environment interaction (nominal $p=0.023$; not significant in the replication), Study~1 verbal skepticism incurs $+14.3$\,s latency with no accuracy gains, and Stage-2 execution scaffolding replicates on DeepSeek ($+16.0$\,pp $E_{\text{inapp}}$). Third, Exploratory Study~2's apparent synergy failed to replicate after fixing serialization and budget-reporting bugs---illustrating why rigorous bug auditing and pre-registration matter in coding-agent evaluations.

\ifkeepcuts
\section*{Data Availability}
All 35 task pairs, canonical skills, cryptographic locks, Study~1--3 and replication logs/scores, pre-registered plan (\code{docs/STUDY3_ANALYSIS_PLAN.md}), git-locked harness, figure scripts, and zero-API audits (\code{analysis/reproduce_frozen_audit.py}--\code{reproduce_v4_audit.py}) \ifanonymous are prepared for release upon de-anonymization.\else\ifhaspublicrepo are publicly available at \publicrepourl.\else will be released publicly upon publication.\fi\fi

\section*{Disclosure of AI Assistance}
Separate from the models evaluated as experimental subjects (Section~\ref{sec:protocol}), the authors used generative AI tools only as auxiliary aids for utility scripting and language polishing. The authors conceived the study, authored the manuscript, conducted all analyses, and take full responsibility for all code, data, and claims.
\fi

\ifanonymous\else
\section*{Acknowledgment}
We thank RelayRouter for covering the full cost of the API calls made through its platform for this study. RelayRouter had no role in study design, data analysis, or manuscript conclusions.
\fi

\bibliographystyle{IEEEtran}
\bibliography{IEEEabrv,refs}

\end{document}